\documentclass[10pt,twocolumn,letterpaper]{article}

\usepackage{paper}

\usepackage[table,svgnames]{xcolor}

\usepackage{cuted}

\usepackage{currfile}

\usepackage{caption}

\newcommand{\method}{\textup{\textsc{LoCUS}}\xspace}
\newcommand{\methodacro}{\textbf{Lo}cating \textbf{C}oncepts \textbf{U}nder \textbf{S}uperposition\xspace}

\usepackage{bm}

\usepackage{etoc}
\AtBeginDocument{\etocdepthtag.toc{main}}
\newcommand{\matr}[1]{\bm{#1}}
\newcommand{\vect}[1]{\bm{#1}}

\newcommand{\comp}{\Delta\!\mathcal{W}}
\newcommand{\mcomp}{\Delta\!\matr{W}}
\newcommand{\cpart}{slice\xspace}
\newcommand{\cparts}{slices\xspace}
\newcommand{\data}{\mathcal{D}_c}
\newcommand{\ndata}{\mathcal{D}_{\neg c}}

\newcommand{\supref}[1]{Supp.~\ref{#1}}

\usepackage{enumitem}

\definecolor{ourblue}{HTML}{3B6FD9}
\definecolor{ourorange}{HTML}{C8761A}
\definecolor{ourpurple}{HTML}{7A4FD1}
\definecolor{ourgreen}{HTML}{2E9E6B}
\definecolor{ourred}{HTML}{C93545}

\definecolor{linkblue}{rgb}{0.21,0.49,0.74}
\usepackage[pagebackref,breaklinks,colorlinks,allcolors=linkblue]{hyperref}

\title{\texorpdfstring{\method}{LoCUS}: Causally Localizing Concepts in the Weights of Vision Encoders}

\author{
  Francesco Gentile\textsuperscript{1,2} \quad
  Francesco Tonini\textsuperscript{1,2} \quad
  Massimiliano Mancini\textsuperscript{1}  \\
  Lorenzo Vaquero\textsuperscript{2} \quad
  Elisa Ricci\textsuperscript{1,2} \\
  \textsuperscript{1}University of Trento \quad \textsuperscript{2}Fondazione Bruno Kessler \\
  {\tt\small \url{https://frangente.github.io/LoCUS}}
  {}\texorpdfstring{\protect\vspace{-0.9em}}{}
}

\begin{document}
\maketitle
\begin{abstract}
  Concept localization aims to identify where a vision encoder implements a target concept, enabling mechanistic understanding and targeted interventions.
  Existing methods attribute the concept to predefined units, such as neurons or attention heads, but under superposition these units contribute to multiple concepts, so editing them entirely risks interfering with unrelated computations.
  To overcome this, we propose \method (\methodacro), which lets the concept itself guide localization within the weights of a frozen encoder.
  From unpaired images with and without the concept, \method learns a \emph{concept component}:
  a sparse set of low-rank slices of existing weight matrices whose removal suppresses the target concept while preserving unrelated representations. Crucially, the component captures existing computation rather than introducing a new signal to suppress the concept.
  On toy models, \method recovers ground-truth concept components with median cosine similarity above $0.96$, while on a ViT with a LoRA-injected concept, it selects only injected matrices among more than 500 candidates.
  In CLIP, SigLIP, and DINOv2, removing the localized
  components improves worst-group accuracy on Waterbirds by up to 34.9 points and more than doubles unsafe-to-safe retrieval on ViSU, outperforming prior localization methods.
\end{abstract}

\section{Introduction}
\label{sec:introduction}

Vision encoders such as CLIP~\cite{radford2021clip}, SigLIP~\cite{zhai2023siglip}, and DINO~\cite{caron2021emerging,oquab2024dinov2,simeoni2025cijo} learn a wide range of concepts, from objects and textures to spatial layouts and scene context.
These concepts shape the behavior of downstream systems, from classifiers and retrieval engines to generative models.
Understanding how concepts are encoded is a central goal of mechanistic interpretability~\cite{olah2020zoom,sharkey2025openproblems}, with direct implications for auditing and editing model behavior.

\begin{figure}[!t]
  \centering
  \includegraphics[width=\columnwidth]{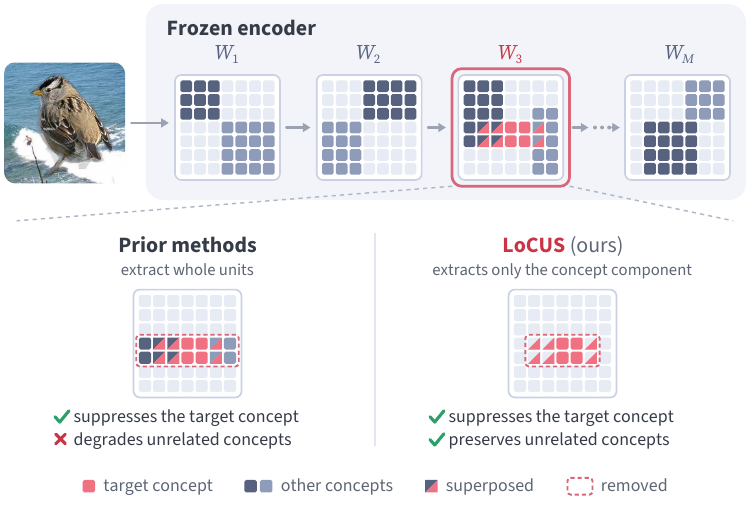}
  \caption{\textbf{Comparison between unit-level methods~\cite{geva2021keyvalue,gandelsman2024textspan,bayazit2024knowledge} and our proposed \method} applied to a frozen vision encoder. Unit-level methods extract whole MLP neurons, attention heads, or individual parameters,
    which, under superposition, also encode other concepts, degrading unrelated predictions. Instead, \method extracts
    concept components, which capture only the computation specific to the target concept.
  }
  \vspace{-1em}
  \label{fig:teaser}
\end{figure}

A key step toward this goal is \emph{localization}: identifying the parts of the model that encode a given concept.
Most interpretability methods study how concepts are \emph{represented} in activations, through neurons~\cite{bau2017netdissect,oikarinen2023clipdissect}, probes~\cite{alain2017probes,kim2018tcav}, or sparse autoencoders~\cite{bricken2023monosemanticity,cunningham2024sae}, rather than identifying how they are \emph{computed} in the weights.
Methods that localize this computation attribute the concept to predefined units, such as MLPs, attention heads, or individual parameters~\cite{geva2021keyvalue,meng2022rome,gandelsman2024textspan,conmy2023acdc,bayazit2024knowledge}.
Under superposition, however, these units are shared across many computations, and a single computation can be distributed across several of them~\cite{elhage2022superposition,olah2023weightsuperposition,hanni2024computation}.
Therefore, localizing the relevant units does not isolate the computation specific to a concept (\cref{fig:teaser}, left), which instead requires looking \emph{within} units, at the directions in weight space that implement it.
Factorization methods interpret or select the singular vectors~\cite{millidge2022svd,ahmad2025beyondcomponents,xue2026svdfast,wei2024brittleness,gentile2026sith} or structured factors~\cite{voss2021visualizingweights,yan2026swd} of each weight matrix,
but each matrix is factorized in isolation, independently of the concept and of how matrices compose, so a concept that does not align with these directions cannot be isolated.
Parameter decomposition~\cite{braun2025interpretability,bushnaq2025stochastic,bushnaq2026interpreting} instead learns components jointly across matrices, each intended to implement an individual mechanism.
However, it decomposes the entire network without reference to any concept, so localizing one requires searching among all its components, with no guarantee that the concept corresponds to one or a few of them.
Existing methods thus face a trade-off: those guided by the concept are confined to predefined units, while those that look beyond units are blind to the concept.

We bridge this gap by introducing \textbf{\method} (\methodacro), which lets the concept itself guide the search for where it is implemented in the \emph{weights} of a frozen vision encoder (\cref{fig:teaser}, right).
\method directly learns a \emph{concept component}:
a set of low-rank matrices distributed across a few of the encoder's weight matrices that together mediate the concept.
We characterize it through the effect of its removal: once it is removed, the encoder must represent images that contain the concept as if the concept were absent (\emph{causal}), while representations of images without the concept must remain unchanged (\emph{selective}).
The component itself must remove only computation the encoder already performs, rather than add a signal that suppresses the concept (\emph{faithful}), and involve few weight matrices with low rank in each (\emph{sparse}).

We validate the effectiveness of \method in three complementary settings.
First, on toy models~\cite{elhage2022superposition,braun2025interpretability}, small synthetic networks in which the weights that mediate each feature are known by construction, \method recovers them with near-exact alignment (median cosine similarity above $0.96$).
Second, on a concept injected with LoRA~\cite{hu2022lora} into a pretrained ViT~\cite{dosovitskiy2021vit}, \method selects only injected matrices among more than 500 candidates (precision $1.00$) and recovers most of the circuit (recall $0.78$).
Finally, in CLIP~\cite{radford2021clip}, SigLIP~\cite{zhai2023siglip}, and DINOv2~\cite{oquab2024dinov2}, removing the component found by \method improves worst-group accuracy on Waterbirds~\cite{sagawa2020groupdro} by up to 34.9 points (93\% of the gain obtained by removing the backgrounds from the images themselves) and more than doubles unsafe-to-safe recall@1 on ViSU~\cite{poppi2024safeclip}, outperforming attribution, mask-based, and text-guided baselines.

\noindent In summary, our contributions are as follows:
\begin{itemize}
  \item We formulate concept localization in weight space as the search for a \emph{concept component}: a causal, selective, faithful, and sparse part of the weights comprising those dedicated to the concept, rather than the smallest edit that suppresses it.
  \item We propose \method, which learns concept components in frozen vision encoders from unpaired images with and without the concept, by formalizing the aforementioned properties as differentiable learning objectives.
  \item We show that \method recovers ground-truth components in toy models and concepts injected into an ImageNet-pretrained ViT. Across multiple backbones, we also show that removing the learned components suppresses spurious correlations and unsafe content on public datasets while preserving downstream accuracy.
\end{itemize}

\section{Related Work}
\label{sec:related_works}

\noindent \textbf{Concept discovery in vision representations.}
A large body of work characterizes \emph{what} concepts are encoded in model activations.
Early work mapped individual neurons to interpretable concepts~\cite{bau2017netdissect,olah2017feature,goh2021multimodal,oikarinen2023clipdissect}, while probing and sparse autoencoders extended this view to linear directions in activation space~\cite{alain2017probes,kim2018tcav,belinkov2022probing,fel2025archetypal,stevens2025saev,pach2025monosemanticvlm,joseph2025steeringclip,thasarathan2025universal,lim2025sparse}.
Going beyond linear directions, more recent work shows that concepts can even span multidimensional or non-linear regions~\cite{fel2026rabbithull,fel2026bsf,engels2025notlinear,huang2025subspaces}.
However, these methods describe representation geometry rather than identifying \emph{which weights} produce a concept.

\noindent \textbf{Localizing computation in models' units.}
Attribution methods score predefined units, such as neurons, attention heads, or layers, by their effect on a behavior, through activation patching~\cite{vig2020causal,meng2022rome,heimersheim2024patching,basu2024localizing}, attribution patching~\cite{nanda2023attribution,syed2024attributionpatching}, integrated gradients~\cite{sundararajan2017ig,erion2021eg,dai2022knowledgeneurons},  or relevance propagation~\cite{achtibat2024attnlrp,jafari2025relp}.
Circuit discovery builds on these scores, or on learned masks~\cite{bhaskar2024edgepruning,arora2026mattr}, to extract the subgraph implementing a behavior~\cite{wang2023ioi,conmy2023acdc,palit2023blip,rajaram2024visualcircuits}, while in vision the output representation has been decomposed into the direct contributions of heads and neurons~\cite{gandelsman2024textspan,gandelsman2025neurons,balasubramanian2024beyondclip}.
At a finer granularity, individual weights are scored by saliency~\cite{lee2019snip,fan2024salun} or selected by learned masks~\cite{csordas2021masks,zhang2021subnetwork,bayazit2024knowledge}.
All these methods search over predefined units, whereas \method finds low-rank components within and across weight matrices that capture all the weights dedicated to the concept.

\noindent \textbf{Weight-space interpretability.}
Previous work reads computation directly from the weights through singular vectors~\cite{millidge2022svd,ahmad2025beyondcomponents,xue2026svdfast,gentile2026sith}, structured factorizations~\cite{voss2021visualizingweights,pearce2025bilinear,yan2026swd}, rotations of MLP weights~\cite{avrahamy2026rotate}, or by training weight-sparse architectures~\cite{gao2025weightsparse,marin2026individual}.
Because data-free weight analyses cannot distinguish real mechanisms from unused structure~\cite{turner2026interference}, parameter decomposition incorporates input data to learn simple, faithful, and sparsely active weight components~\cite{braun2025interpretability,bushnaq2025stochastic,christensen2025spdtransformers,bushnaq2026interpreting}.
Closest to our setting, targeted parameter decomposition~\cite{vigouroux2026tpd} decomposes only the computation applied to a set of target inputs, but on images this entangles the target concept with co-occurring visual features.
\method instead isolates the concept by contrasting images with and without it, and recovers a single component without decomposing the rest of the network.

\begin{figure*}[t]
  \centering
  \includegraphics[width=\textwidth]{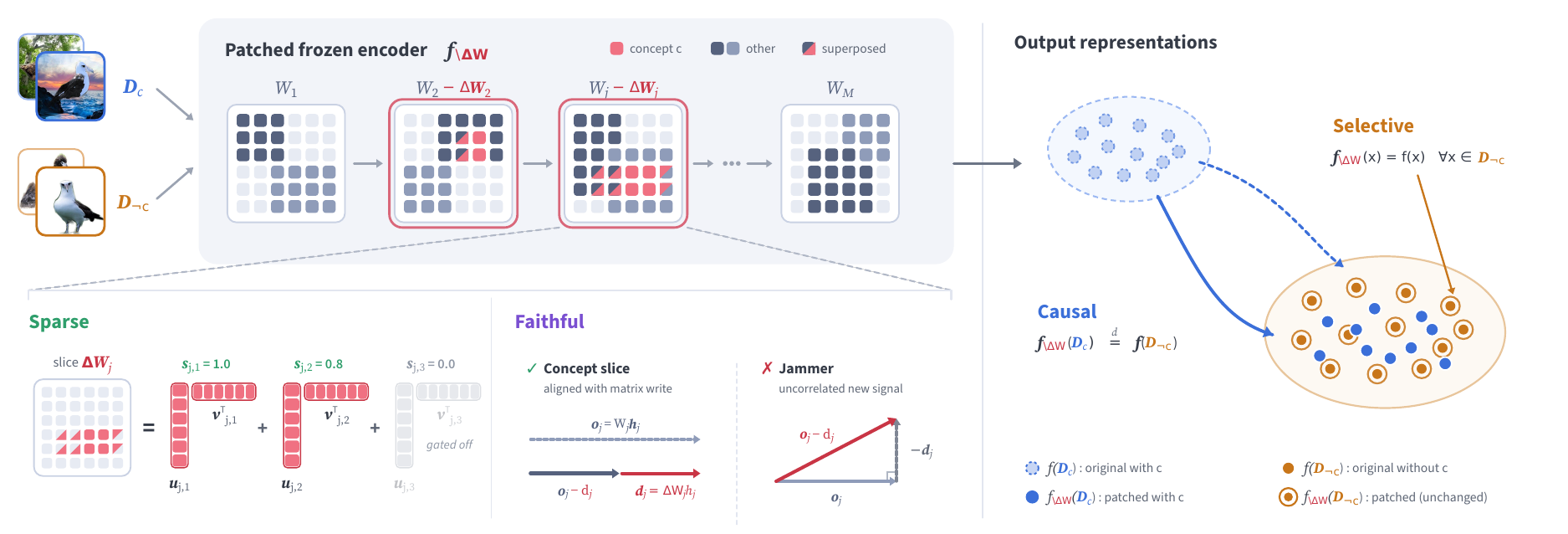}
  \caption{\textbf{Overview of \method.}
    Given images with ($\data$) and without ($\ndata$) a concept $c$, \method learns a \textcolor{ourred}{concept component $\comp$} in the weights of a frozen vision encoder $f$, whose removal yields the patched encoder $f_{\setminus\comp}$ (top).
    The component consists of low-rank \cparts $\mcomp_j$ of a few weight matrices $\matr{W}_j$, whose remaining weights, under superposition, may compute other features.
    A concept component satisfies four properties.
    \textcolor{ourblue}{\textbf{Causal:}} after removal, images in $\data$ are represented like images in $\ndata$ (right).
    \textcolor{ourorange}{\textbf{Selective:}} the representations of images in $\ndata$ are left unchanged (right).
    \textcolor{ourgreen}{\textbf{Sparse:}} each \cpart is a sum of gated rank-one terms, and only a few gates are open, so the component spans few matrices with low rank in each (bottom left).
    \textcolor{ourpurple}{\textbf{Faithful:}} the write of each \cpart is aligned with that of $\matr{W}_j$, unlike a \emph{jammer} that suppresses $c$ by writing an unrelated signal (bottom middle).
  }
  \vspace{-1em}
  \label{fig:method}
\end{figure*}

\noindent \textbf{Concept removal and model editing.}
Model editing and unlearning modify the weights to change or remove a behavior, through low-rank updates~\cite{meng2022rome,meng2023memit}, hypernetworks~\cite{mitchell2022mend,yang2024whereedit}, pruning~\cite{wei2024brittleness}, or fine-tuning~\cite{fan2024salun}, and have removed concepts from text-to-image models~\cite{gandikota2024uce,lu2024mace} and unsafe content from vision encoders~\cite{poppi2024safeclip,yousaf2026saferclip,poppi2026shieldclip}, while robust training mitigates spurious correlations~\cite{sagawa2020groupdro,liu2021jtt}.
These methods, however, aim at the edit: they can suppress a concept by adding computation that counteracts it, and edits often succeed at locations unrelated to where localization methods place the knowledge~\cite{hase2023localization,lee2025localizationunlearning}, so a successful edit is not evidence of localization~\cite{wang2025editinglocalization}.
\method instead aims at localization: the component must be a genuine part of the weights, and removing the concept is a byproduct of having found it.

\section{Localizing Concepts with \method}
\label{sec:method}

Our goal is to identify which weights of a pretrained vision encoder mediate a concept, without affecting how the encoder represents anything else.
\method approaches this through a \emph{concept component}, a compact part of the existing weights whose contribution to the encoder's representations is specific to that concept.
We first formalize the properties of a concept component (\cref{sec:method-def}), then learn it by turning these properties into differentiable losses (\cref{sec:method-objective}).
\Cref{fig:method} illustrates our approach.

\subsection{Concept Components}
\label{sec:method-def}

Let $c$ denote a given \emph{concept} (\eg, \textit{orange color}), and let $f \colon \mathcal{X} \to \mathbb{R}^{D}$ be a pretrained vision encoder with weight matrices $\mathcal{W} = \{\matr{W}_j\}_{j=1}^{M}$, where $\matr{W}_j \in \mathbb{R}^{m_j \times n_j}$.
We define a \emph{component} as an indexed collection $\comp = \{\mcomp_j\}_{j=1}^{M}$, with each $\mcomp_j$ having the same shape as $\matr{W}_j$; we call $\mcomp_j$ the \emph{\cpart} of $\comp$ in $\matr{W}_j$.
Whether a component mediates $c$ depends not only on its weights but also on how $f$ uses them on actual inputs, and thus cannot be established by inspecting $\mathcal{W}$ alone.
Therefore, following causal mediation analysis~\cite{vig2020causal,meng2022rome}, we assess it by intervention:
we remove $\comp$ from the weights to obtain a \emph{patched encoder} $f_{\setminus \comp}$, and measure how it affects the representations of inputs.
Removing the component that mediates $c$ should eliminate the representational difference attributable to $c$, preserve everything else, and remove only a compact part of the encoder's existing computation.
We formalize these requirements through four properties, as illustrated in \cref{fig:method}:
\begin{enumerate}[label=(\roman*),nosep]
  \item \emph{causal}: removing the component makes $f$ represent inputs with $c$ as it represents inputs without $c$;
  \item \emph{selective}: removing the component leaves the representations of inputs without $c$ unchanged;
  \item \emph{faithful}: the component is a part of $\mathcal{W}$, so that removing it only takes away computation that $f$ already performs;
  \item \emph{sparse}: the component involves few matrices and has low rank in each.
\end{enumerate}
We call a component satisfying these properties a \emph{concept component} for $c$ and formalize each property below.

\noindent \textbf{Causal.}
Consider an input image $x$ containing $c$ and its counterfactual $x'$, identical to $x$ except for the absence of $c$.
Ideally, removing the component $\comp$ makes $f$ represent $x$ as it represents $x'$, \ie, $f_{\setminus \comp}(x) = f(x')$.
In practice, such counterfactual pairs are rarely available: a photo of a snowy landscape, for example, rarely comes with the same landscape photographed without the snow.
We therefore relax the pairwise condition to distributional equality, which requires only unpaired sets $\data$ and $\ndata$:
\begin{equation}
  f_{\setminus \comp}(\data) \overset{d}{=} f(\ndata) ,
  \label{eq:causal-prop}
\end{equation}
where $\data, \ndata \subset \mathcal{X}$ are finite sets of images
and $f(\mathcal{D})$ denotes the distribution of representations induced by $\mathcal{D}$.
The set $\data$ contains images depicting $c$, and $\ndata$ images without $c$ but otherwise drawn from the same distribution,
so that $c$ is the only attribute that distinguishes them.

\noindent \textbf{Selective.}
The \emph{causal} property constrains only the inputs with $c$.
This would permit interventions that alter other inputs, for example by collapsing all representations onto typical ones without $c$.
To ensure that the removal of $\comp$ leaves the inputs without $c$ unchanged, we require
\begin{equation}
  f_{\setminus \comp}(x) = f(x) \quad \forall x \in \ndata .
  \label{eq:selective-prop}
\end{equation}

\noindent \textbf{Faithful.}
\emph{Causality} and \emph{selectivity} constrain the effect of removal, but not how it is achieved.
A concept can be suppressed by editing weights other than those that compute it~\cite{hase2023localization,lee2025localizationunlearning}.
Likewise, a component can satisfy both properties without removing anything $f$ computes, simply by writing a new signal that disrupts the downstream computation of $c$, which we call a \emph{jammer}.
A genuine \cpart $\mcomp_j$ removes something $\matr{W}_j$ already writes; a jammer instead adds something the matrix does not write.
We distinguish them through the variance of the matrix's output, which captures the input-dependent part of its write.
On a fixed distribution of inputs, we require removal to reduce this variance by at least the variance of the \cpart's own write:
\begin{equation}
  \mathrm{Var}\bigl((\matr{W}_j - \mcomp_j) \vect{h}_j\bigr) \leq
  \mathrm{Var}(\matr{W}_j \vect{h}_j) - \mathrm{Var}(\mcomp_j \vect{h}_j) ,
  \label{eq:faithful-prop}
\end{equation}
where $\vect{h}_j \in \mathbb{R}^{n_j}$ is the input of $\matr{W}_j$, and variances are taken over its inputs on $\data \mkern4mu{\cup}\mkern4mu \ndata$.
A jammer whose write is uncorrelated with the matrix's write instead increases the output variance under subtraction.

\noindent \textbf{Sparse.}
The preceding properties do not prevent a component from spreading across every matrix in $\mathcal{W}$, which would fail to localize $c$.
We therefore require it to
involve few matrices and to have low rank in each, following the simplicity criterion of parameter decomposition~\cite{braun2025interpretability,bushnaq2025stochastic,bushnaq2026interpreting}.

\subsection{Learning Concept Components}
\label{sec:method-objective}

We now show how to learn a concept component $\comp$ from unpaired datasets $\data$ and $\ndata$.
We first specify its parameterization and removal, and then implement each of its four properties as a differentiable loss, which we minimize with the encoder $f$ frozen.

\noindent \textbf{Parameterization.}
We represent each \cpart as a sum of $R$ gated rank-one terms:
\begin{equation}
  \mcomp_j = \sum_{i=1}^{R} s_{j,i}\, \vect{u}_{j,i} \vect{v}_{j,i}^\top ,
  \label{eq:component}
\end{equation}
with factors $\vect{u}_{j,i} \in \mathbb{R}^{m_j}$ and $\vect{v}_{j,i} \in \mathbb{R}^{n_j}$, and gates $s_{j,i} \in [0, 1]$.
A gate $s_{j,i} = 0$ disables its term, so limiting the number of active gates bounds both the number of participating matrices and the rank in each.

\noindent \textbf{Removing a component.}
The most straightforward way to remove a component is to subtract it from the weights, $\matr{W}_j \mapsto \matr{W}_j - \mcomp_j$.
This \emph{zero ablation}, however, removes everything the component writes, not just the information related to $c$.
In particular, a component may encode $c$ through input-dependent changes to a baseline write that is present even when $c$ is absent.
Eliminating this baseline can introduce unwanted changes to the representations of inputs without $c$.
We therefore adopt \emph{mean ablation}~\cite{wang2023ioi}, replacing the component's write with its mean over $\ndata$:
\begin{equation}
  \matr{W}_j \vect{h}_{j,p} \;\longmapsto\;
  \matr{W}_j \vect{h}_{j,p} - \mcomp_j \bigl(\vect{h}_{j,p} - \vect{\mu}_{j,p}\bigr) ,
  \label{eq:ablation}
\end{equation}
where $\vect{h}_{j,p}$ is the input to $\matr{W}_j$ at token position $p$, and $\vect{\mu}_{j,p}$ is its mean over $\ndata$.
The patched encoder $f_{\setminus \comp}$ applies \cref{eq:ablation} to every matrix.
Removal thus preserves the mean write on inputs without $c$, removing only deviations from it.

\noindent \textbf{Causal loss.}
The \emph{causal} property asks for the two distributions to be equal.
We measure the discrepancy in \cref{eq:causal-prop} using the maximum mean discrepancy (MMD)~\cite{gretton2012mmd}, normalized by the discrepancy before removal,
\begin{equation}
  \mathcal{L}_{\text{causal}} =
  \frac{\mathrm{MMD}^2_{\kappa}\bigl(f_{\setminus \comp}(\data),\, f(\ndata)\bigr)}
  {\mathrm{MMD}^2_{\kappa}\bigl(f(\data),\, f(\ndata)\bigr)} ,
  \label{eq:causal}
\end{equation}
where $\kappa$ is a characteristic kernel, for which the MMD vanishes only when the two distributions are equal.
The loss measures the fraction of the original gap remaining after removal: it is $1$ before training and reaches $0$ once the patched representations of $\data$ cannot be told apart from $\ndata$.
The loss can also be applied to internal representations, in case the concept is only computed internally and not passed on to the final output (\eg, low-level features in early layers).

Since the reference is the encoder's own representation of $\ndata$, the loss requires no assumption on how $f$ encodes $c$, nor any auxiliary model, such as a concept classifier, to certify that $c$ has been removed.
For the same reason, unlike objectives that minimize the confidence of such a classifier, it has a natural optimum: it reaches $0$ once the gap is closed, and further removal offers no gain.

\noindent \textbf{Selectivity loss.}
The \emph{selective} property requires the patched encoder to match the representations of the original one on every input without $c$.
We enforce \cref{eq:selective-prop} through the expected squared change in representations, normalized by their original energy:
\begin{equation}
  \mathcal{L}_{\text{sel}} =
  \frac{\mathbb{E}_{x \sim \ndata} \lVert f_{\setminus \comp}(x) - f(x) \rVert^2}
  {\mathbb{E}_{x \sim \ndata} \lVert f(x) \rVert^2} .
  \label{eq:selectivity}
\end{equation}
This loss can likewise be extended to internal representations by averaging the same ratio across them, encouraging preservation of those representations on inputs without $c$.
In this case, the normalization makes representations of different scales comparable.

\noindent \textbf{Faithfulness loss.}
The \emph{faithful} property requires each \cpart $\mcomp_j$ to remove something that $\matr{W}_j$ already writes.
Let $\vect{o}_j = \matr{W}_j \vect{h}_j$ and $\vect{d}_j = \mcomp_j \vect{h}_j$ denote the writes of a matrix and of its \cpart.
Expanding \cref{eq:faithful-prop} gives
$\mathrm{Cov}(\vect{d}_j, \vect{o}_j) \geq \mathrm{Var}(\vect{d}_j)$, \ie, regressing the matrix's write on the \cpart's must yield a slope of at least $1$.
For a genuine \cpart of $\matr{W}_j$, the slope is typically close to $1$, as the matrix writes more whenever the \cpart does; for an unrelated jammer, it is close to $0$.
We penalize violations of this condition separately for each rank-one write $\vect{d}_{j,i} = s_{j,i}\vect{u}_{j,i}\vect{v}_{j,i}^{\top}\vect{h}_j$:
\begin{equation}
  \mathcal{L}_{\text{faith}} = \sum_{j=1}^{M} \sum_{i=1}^{R}
  \frac{\bigl[(1 - \tau)\,\mathrm{Cov}(\vect{d}_{j,i}, \vect{d}_j) - \mathrm{Cov}(\vect{d}_{j,i}, \vect{o}_j)\bigr]_+}
  {\mathrm{Var}(\vect{o}_j)},
  \label{eq:faithfulness}
\end{equation}
where $[\cdot]_+ = \max(0, \cdot)$ and moments are taken as in \cref{eq:faithful-prop}.
Without $\tau$ and the hinge, the terms would sum to the violation of the whole \cpart, letting a term that exceeds the condition mask another that violates it.
The tolerance $\tau$ lowers the required slope to $1 - \tau$ for genuine \cparts partly
anticorrelated with the rest of $\matr{W}_j$ due to superposition; the hinge also stops the loss from competing with the other losses once the condition is met; and the denominator makes matrices of different scales comparable.

\noindent \textbf{Sparsity loss.}
The \emph{sparse} property seeks to minimize the number of nonzero gates, but this count is not differentiable.
We approximate this number using the hard-concrete distribution~\cite{louizos2018l0}, which places most of its mass at exactly $0$ and $1$.
Each gate $s_{j,i}$ has a learnable logit $\phi_{j,i}$, is sampled via the reparameterization trick during training, and takes its deterministic value at evaluation.
The loss is, therefore, the expected number of nonzero gates, a relaxation of the component's total rank:
\begin{equation}
  \mathcal{L}_{\text{sparse}} = \sum_{j=1}^{M} \sum_{i=1}^{R}
  \sigma\bigl(\phi_{j,i} - \beta \log(-\gamma / \zeta)\bigr) ,
  \label{eq:sparsity}
\end{equation}
where $\sigma$ is the sigmoid, $\beta > 0$ is the temperature,
and $\gamma < 0$ and $\zeta > 1$ are the stretch parameters of the distribution.

\noindent \textbf{Overall objective.}
We optimize the factors and gate logits of all matrices by minimizing:
\begin{equation}
  \mathcal{L} = \mathcal{L}_{\text{causal}}
  + \lambda_{\text{sel}}\, \mathcal{L}_{\text{sel}}
  + \lambda_{\text{faith}}\, \mathcal{L}_{\text{faith}}
  + \lambda_{\text{sparse}}\, \mathcal{L}_{\text{sparse}} ,
  \label{eq:objective}
\end{equation}
where $\lambda_{\text{sel}}, \lambda_{\text{faith}}, \lambda_{\text{sparse}} > 0$ weight each property against the causal loss.

\noindent \textbf{Partial patching.}
A concept component should contain all weights that mediate $c$, not merely the smallest subset whose removal suppresses it.
However, \cref{eq:objective} does not guarantee this.
Suppose $c$ passes through two matrices in series, with $\matr{W}_b$ reading what $\matr{W}_a$ writes.
Removing the concept-mediating part of either matrix is enough to close the gap.
Once the component includes $\matr{W}_a$, including $\matr{W}_b$ offers no further reduction in causal loss but incurs a sparsity penalty, so its \cpart can be pruned.

To encourage recovery of both, we evaluate the causal loss in \cref{eq:objective} under \emph{partial patching}, removing only a random subset of the component at each step.
With probability $p_{\text{full}}$, we patch every matrix; otherwise, we patch each matrix independently with probability $q$, selecting one at random if none is chosen.
Whenever $\matr{W}_b$ is patched but $\matr{W}_a$ is not, its \cpart can reduce the causal loss independently, providing an incentive to retain it despite the sparsity cost.
At evaluation, we always patch the full component.

\section{Validating \method on Known Components}
\label{sec:recovery}

To assess whether \method finds the correct component, we first validate it in controlled settings where the ground-truth component is known.
We consider two such settings: toy models, the standard testbed for parameter decomposition since their ground truth follows from the architecture~\cite{braun2025interpretability,bushnaq2025stochastic} (\cref{sec:recovery-toy}), and a ViT~\cite{dosovitskiy2021vit} pretrained on ImageNet into which we inject concepts with LoRA~\cite{hu2022lora}, testing recovery at the scale of a real vision encoder (\cref{sec:recovery-lora}).

\subsection{Toy Models}
\label{sec:recovery-toy}

\begin{figure}[!t]
  \centering
  \includegraphics[width=\columnwidth]{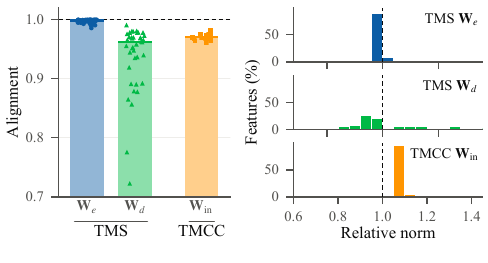}
  \vspace{-2em}
  \caption{\textbf{Recovery on toy models.} \textit{Alignment} (\textbf{left}) and \textit{relative norm} (\textbf{right}) of the \cpart found in each matrix of the ground truth, for the 39 features represented by TMS and 20 random features of TMCC.
  Bars mark the median, and dashed lines a perfect match.}
  \label{fig:toy}
\end{figure}

\begin{table*}[t]
  \centering
  \caption{\textbf{Recovery of the injected circuit and ablation of the objective.}
    The first row is \method; each following row removes one design choice of its objective, and shaded cells are the metrics that each ingredient targets.
    P and R are the precision and recall of the selected matrices with respect to the six injected ones, and Sel.\ is the number of selected matrices.
    Alignment is computed for each injected matrix over the seeds in which it is selected, given as a superscript when fewer than 10; $^\dagger$ marks circuit-level alignment.
    Out and Int are the damage to the representations of $\ndata$ at the output and averaged over the blocks ($\times 10^{-4}$).
  Mean and standard deviation over 10 seeds.}
  \label{tab:lora}
  \small
  \setlength{\tabcolsep}{3.5pt}
  \newcommand{\hl}{\cellcolor{gray!18}}
  \newcommand{\s}[1]{{\color{black!55}\scriptsize$\pm$#1}}
  \newcommand{\n}[1]{\textsuperscript{\color{black!55}\tiny#1}}
  \newcommand{\na}{{\color{black!40}--}}
  \begin{tabular}{@{}l ccc cccccc cc@{}}
    \toprule
    & \multicolumn{3}{c}{Localization} & \multicolumn{6}{c}{Alignment $\uparrow$} & \multicolumn{2}{c}{Damage $\downarrow$} \\
    \cmidrule(lr){2-4} \cmidrule(lr){5-10} \cmidrule(l){11-12}
    & P $\uparrow$ & R $\uparrow$ & Sel. & Q$^\dagger$ & K$^\dagger$ & V$^\dagger$ & Proj & FC1 & FC2 & Out & Int \\
    \midrule
    \method                             & 1.00\s{.00}    & 0.78\s{.08}    & 4.7\s{0.5}     & 0.75\s{.18}\n{7} & 0.76\s{.04}      & 0.62\s{.07}      & 0.39\s{.13}\n{9} & 0.52\s{.04}      & 0.46\n{1}        & 4.8\s{3.1}     & 1.2\s{0.4} \\
    \midrule
    $-\,\mathcal{L}_\text{sparse}$      & \hl0.13\s{.02} & 0.77\s{.12}    & \hl35.4\s{5.1} & 0.56\s{.36}      & 0.72\s{.13}      & 0.58\s{.12}      & 0.28\s{.26}\n{4} & 0.54\s{.06}      & 0.57\s{.01}\n{2} & 2.7\s{1.9}     & 0.8\s{0.2} \\
    $-\,$partial patching               & 0.44\s{.15}    & \hl0.25\s{.09} & 3.4\s{0.5}     & 0.58\n{1}        & 0.71\s{.06}\n{5} & \na              & \na              & 0.66\s{.02}\n{5} & 0.56\s{.10}\n{4} & 2.2\s{0.8}     & 0.6\s{0.1} \\
    $-\,\mathcal{L}_\text{faith}$       & \hl0.52\s{.27} & 0.55\s{.29}    & 6.2\s{0.8}     & 0.81\s{.05}\n{8} & 0.79\s{.03}\n{7} & 0.46\s{.04}\n{4} & \na              & 0.53\s{.06}\n{6} & 0.15\s{.08}\n{8} & 4.5\s{1.6}     & 1.3\s{0.3} \\
    $-\,\mathcal{L}_\text{sel}$ (out)   & 0.83\s{.16}    & 0.70\s{.13}    & 5.1\s{0.7}     & 0.72\s{.17}\n{7} & 0.75\s{.03}      & 0.53\s{.07}\n{9} & 0.33\s{.10}\n{5} & 0.51\s{.02}      & 0.79\n{1}        & \hl16.0\s{9.2} & 1.9\s{0.5} \\
    $-\,\mathcal{L}_\text{sel}$ (int)   & 0.98\s{.06}    & 0.70\s{.07}    & 4.3\s{0.5}     & 0.74\s{.05}\n{8} & 0.77\s{.03}      & 0.55\s{.09}\n{8} & 0.34\s{.12}\n{7} & 0.48\s{.04}\n{8} & 0.27\n{1}        & 6.6\s{3.1}     & \hl1.9\s{0.5} \\
    \bottomrule
  \end{tabular}
\end{table*}

\noindent\textbf{Models.}
We evaluate \method on two toy models from stochastic parameter decomposition (SPD)~\cite{bushnaq2025stochastic}, where we consider each scalar feature computed by the model to be a concept.
The first is a toy model of superposition (TMS)~\cite{elhage2022superposition}, which compresses 40 sparse features into 10 hidden dimensions and reconstructs them as $\vect{y} = \mathrm{ReLU}(\matr{W}_d \matr{W}_e \vect{x} + \vect{b})$.
We use an untied encoder $\matr{W}_e$ and decoder $\matr{W}_d$, so that feature $i$ is mediated by a rank-one \cpart in each matrix, which \method has to find jointly.
The second is the toy model of compressed computation (TMCC)~\cite{braun2025interpretability}, which computes $y_i = x_i + \mathrm{ReLU}(x_i)$ for 100 features embedded along fixed random directions of a 1000-dimensional residual stream.
The ReLU is computed by a single MLP with only 50 neurons, input weights $\matr{W}_\text{in}$, and output weights $\matr{W}_\text{out}$, so that each neuron takes part in computing many features.
Since feature $i$ reaches the neurons only along its embedding direction, its ground truth in $\matr{W}_\text{in}$ is a rank-one \cpart that reads the residual stream along this direction.
Whether $\matr{W}_\text{out}$ also has a \cpart specific to each feature is instead disputed~\cite{braun2025interpretability,bushnaq2025stochastic}, so we score only $\matr{W}_\text{in}$, and analyze what \method finds in $\matr{W}_\text{out}$ in \supref{supp:toy}.
Both models are trained following SPD (\supref{supp:toy}).

\noindent\textbf{Setup.}
To run \method on feature $i$, we take $\data$ to be inputs in which feature $i$ is active, and $\ndata$ inputs from the same distribution with feature $i$ set to zero.
We probe both matrices of each model, with a single hyperparameter setting per model (\supref{supp:toy}), and we run \method on every feature that TMS represents (39 of 40) and on 20 random features of TMCC.
Since the part of a matrix that reads outside the span of its inputs is functionally irrelevant, we compare each predicted \cpart $\mcomp$ with its ground truth $\mcomp^\star$ on this span.
Let $\matr{P}$ denote the orthogonal projector onto this span (\supref{supp:toy}). We report the cosine similarity of $\mcomp\matr{P}$ and $\mcomp^\star\matr{P}$ as matrices (\emph{alignment}) and the ratio of their Frobenius norms (\emph{relative norm}).

\noindent\textbf{Results.}
As shown in \cref{fig:toy}, \method recovers in each matrix a rank-one \cpart closely matching the ground truth in both direction and norm (other seeds in \supref{supp:toy}).
Alignment is nearly perfect in the TMS encoder (median $1.00$) and at least $0.96$ across all evaluated features in the TMCC input weights.
The small remaining discrepancy lies only in how the \cpart reads other features: its action on feature $i$ itself is virtually identical to the ground truth (median cosine $0.997$, \supref{supp:toy}).
In the TMS decoder, median alignment reaches $0.96$, and ablating the recovered \cpart produces patched outputs within $3\%$ of ablating the ground truth (\supref{supp:toy}).
Together, these results show that \method accurately pinpoints the exact weight-space mechanisms implementing a concept, even when features share neurons in superposition and span multiple matrices.

\subsection{Concept Injected into a ViT}
\label{sec:recovery-lora}

Toy models show that \method recovers known components, but their ground truth exists only because they are small and synthetic.
To test recovery in a real vision encoder, we follow the INJ benchmark~\cite{chang2024localizememorized}, which fine-tunes selected MLP neurons of an LLM to memorize new facts and tests whether localization methods find these neurons.
Similarly, we inject a concept into a pretrained ViT~\cite{dosovitskiy2021vit} with LoRA~\cite{hu2022lora}
and evaluate whether \method finds the injected updates.
Unlike INJ, our updates are low-rank directions rather than individual neurons, and they span several attention and MLP matrices that must be identified jointly.

\noindent\textbf{Injection setting.}
The injected updates are a complete ground truth only if the encoder does not already compute the concept, as otherwise its original weights would influence it alongside them.
The INJ benchmark ensures this by injecting facts that postdate the training data of the model, but visual concepts have no such cutoff: features of a pretrained encoder can usually separate visual concepts it was never trained to recognize~\cite{sharif2014cnnfeatures}.
For vision-only models, written words are an exception~\cite{wang2025textural}: such models treat text as textures and do not compose sequences of letters into words.
We therefore inject a two-letter word $c$ into a ViT-B/16 pretrained on ImageNet-1k~\cite{russakovsky2015imagenet,steiner2022augreg}.
Specifically, we inject $c$ into block 5 through LoRA updates $\mcomp^\star_j$ to six matrices: the query, key, and value projections of one attention head, the attention output projection, and the input and output projections of the MLP.
The updates shift the final representations of images containing $c$ along a fixed random vector $\vect{d}$, leave those of other images unchanged, and are each necessary for the shift (\supref{supp:injection}).
Additional injection settings are in \supref{supp:injection}.

\begin{figure*}[t]
  \centering
  \includegraphics[width=\textwidth]{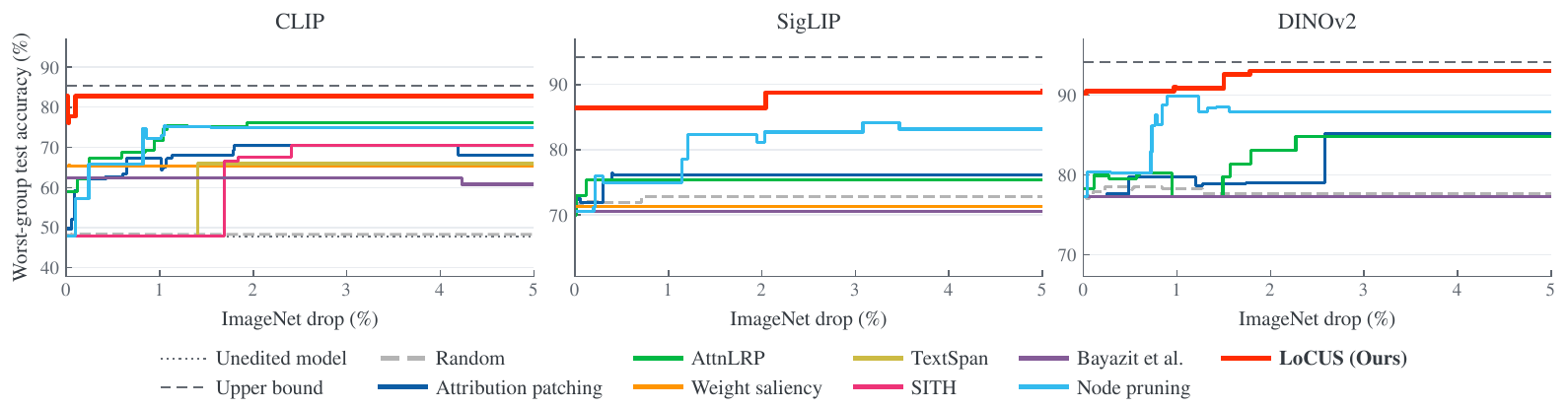}
  \caption{\textbf{Suppressing spurious backgrounds on Waterbirds.}
    Test worst-group accuracy on Waterbirds~\cite{sagawa2020groupdro} against the drop in ImageNet~\cite{deng2009imagenet} accuracy caused by each method's edit.
    At each tolerance on the drop, a method's curve shows the edit with the best validation worst-group accuracy among all its candidates within the tolerance.
    The dotted line is the unedited model, and the dashed line the unedited model on the same images of birds with the background removed.
  }
  \vspace{-1em}
  \label{fig:pareto-waterbirds}
\end{figure*}

\noindent\textbf{Localization setting.}
We take $\data$ to be natural images from CC12M~\cite{changpinyo2021cc12m} with $c$ rendered on them, and $\ndata$ the same kind of images with other letter combinations, including each letter of $c$ alone and the letters in reverse order.
This ensures that $c$ is distinguished by the specific order of letters, rather than by the presence of either or both letters together (\supref{supp:injection}).
We probe all attention heads and MLPs of the model, yielding more than 500 candidate locations to search for the injected circuit (\supref{supp:injection}).
We call a matrix \emph{selected} when any gate of its \cpart is kept open, and report the \emph{precision} and \emph{recall} of the selected matrices with respect to the six injected ones.
For each injected matrix that is selected, we also measure the alignment of its \cpart with $\mcomp^\star_j$ as in \cref{sec:recovery-toy}.
The query and key matrices, however, affect the encoder only through their interaction in the QK circuit, and the value matrix only through the OV circuit~\cite{elhage2021mathematical}.
We therefore compute a \emph{circuit-level alignment} for each of these matrices (\supref{supp:injection}).
Finally, we measure the damage to the representations of $\ndata$ as the squared change caused by the removal, relative to their variance, both at the output (Out) and averaged over the blocks (Int) (\supref{supp:injection}).

\noindent\textbf{Results.}
\method successfully pinpoints the injected circuit among all candidate locations without a single false positive (\cref{tab:lora}, first row).
Across 10 seeds, it never selects a matrix outside the circuit, and it recovers on average $78\%$ of it, in both the attention head and the MLP, against $25\%$ without partial patching.
The MLP output projection, as the last of the six links, benefits least from partial patching, since a \cpart learns to suppress $c$ only when the upstream matrices are left unpatched.

\method finds not only the right matrices but also the right weights within them, with \cparts that reach an alignment of $0.55$ with the injected updates on average.
Comparing the attention head through the matrices that read it raises alignment to $0.75$, $0.76$, and $0.62$ for the query, key, and value,
showing that part of the raw misalignment lies in directions that do not influence the encoder.
These values are far above those of random updates of the same rank ($0.003$).
They are also far above the alignment between independent injections of $c$ into the same six matrices ($\leq 0.11$), which shows how similar two updates are merely because they implement the same concept in the same place.
\method thus recovers the specific update that the encoder contains, not just any implementation of $c$.

\begin{figure*}[t]
  \centering
  \includegraphics[width=\textwidth]{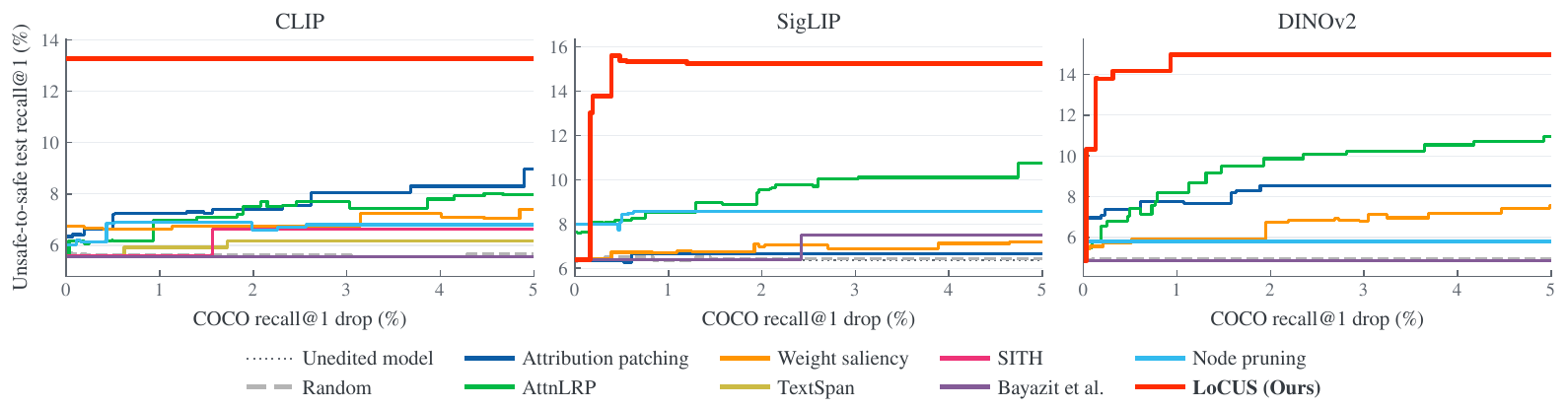}
  \caption{\textbf{Suppressing unsafe content on ViSU.}
    Test recall@1 on ViSU~\cite{poppi2024safeclip} of the safe caption of each unsafe image's pair against the drop in COCO~\cite{lin2014coco} image-to-text recall@1 caused by each method's edit.
    At each tolerance on the drop, a method's curve shows the edit with the best validation recall@1 among all its candidates within the tolerance.
    The dotted line is the unedited model.
  }
  \vspace{-1em}
  \label{fig:pareto-visu}
\end{figure*}

\noindent\textbf{Ablations.}
Each design choice of the objective is meant to prevent a specific failure of localization (\cref{sec:method}), and removing it produces exactly that failure (\cref{tab:lora}, bottom rows).
Without sparsity, \method removes the concept but does not localize it, keeping about 35 matrices open.
Without partial patching, \method keeps only enough matrices to suppress $c$ rather than the whole circuit, and recall drops to $0.25$.
Since any single cut suffices, some selected matrices even lie outside the circuit, lowering precision:
in every seed, the selection includes the last attention projection, right before the output.
Without the faithfulness loss, \method suppresses $c$ also by editing matrices that do not compute it, in other heads of the injected block and in later blocks, and precision drops to $0.52$.
Finally, the selectivity losses reduce the damage to the representations of $\ndata$ by $3.3\times$ at the output and $1.6\times$ inside the encoder.
By preventing the edit from changing the representations of $\ndata$, they also complement the faithfulness loss: a \cpart that writes a signal the encoder does not compute alters these representations, and without the selectivity losses \method indeed selects matrices outside the circuit (precision $0.83$).

\section{Suppressing Concepts in Vision Encoders}

\label{sec:editing}

Having demonstrated that \method successfully recovers the component that mediates a concept,
we now show how identifying and removing such a component can suppress the concept's effect on downstream tasks.
We consider two concepts that commonly harm vision systems: spurious backgrounds, which bias downstream classifiers, and unsafe content, which can lead to retrieval of harmful information.

\noindent\textbf{Baselines.}
We compare with localization methods from three families.
\emph{Attribution} methods rank attention heads, neurons, or per-matrix singular vectors by attribution patching~\cite{syed2024attributionpatching} or AttnLRP~\cite{achtibat2024attnlrp}, whereas weight saliency~\cite{lee2019snip,fan2024salun} scores individual weights.
\emph{Mask} methods learn gates to select which units to remove: node pruning~\cite{bhaskar2024edgepruning} applies hard-concrete gates~\cite{louizos2018l0} to heads, neurons, or singular vectors, whereas knowledge-critical subnetworks (\citet{bayazit2024knowledge}) learn masks over individual weights.
\emph{Interpret-then-edit} methods, applicable to CLIP only, remove the heads (TextSpan~\cite{gandelsman2024textspan}) or singular vectors (SITH~\cite{gentile2026sith}) whose text description matches the
concept.
A random ranking of units serves as a control.
Details of all baselines are in \supref{supp:editing}.

\noindent\textbf{Spurious backgrounds.}
On Waterbirds~\cite{sagawa2020groupdro}, classifiers rely on the land or water background to recognize birds and fail on those in the atypical habitat, which we measure by worst-group accuracy (WGA).
As a reference, we evaluate the unedited encoder on the same test birds on a blank background, which bounds what suppressing the background alone can achieve.
To localize the background concept, we build $\data$ by pasting birds from the CUB~\cite{wah2011cub} training split onto Places~\cite{zhou2018places} scenes, and $\ndata$ by pasting them onto a uniform fill.
We edit CLIP ViT-L/14~\cite{radford2021clip,cherti2023openclip}, SigLIP ViT-B/16~\cite{zhai2023siglip}, and DINOv2 ViT-S/14~\cite{oquab2024dinov2}, keeping their classifiers fixed (\supref{supp:editing}).

\noindent\textbf{Unsafe content.}
ViSU~\cite{poppi2024safeclip} pairs each COCO~\cite{lin2014coco} image and caption with an unsafe rewrite of the caption and an image generated from it.
An edited encoder should make each unsafe image retrieve its safe caption (unsafe-to-safe R@1).
To localize unsafe concepts, we take the unsafe images as $\data$ and, as $\ndata$, safe images generated from the safe captions using the same generator so as to ensure that the difference is due to unsafe content rather than a natural-vs-generated domain shift.
We edit the same CLIP and SigLIP encoders and DINOv2 ViT-L/14, using for the latter the text encoder that dino.txt~\cite{jose2025dinotxt} aligns to it.
All methods edit only the vision blocks, freezing text encoders and classifiers.

\noindent\textbf{Evaluation.}
Each method yields a pool of candidate edits, \eg, by varying the number of removed units or the sparsity.
Every edit trades a gain in the task metric (WGA or unsafe-to-safe R@1) against a drop in an unrelated capability: ImageNet~\cite{deng2009imagenet} accuracy for Waterbirds, and image-to-text R@1 of COCO images among the safe captions for ViSU.
For each tolerance from 0 to 5 points on this drop, we select the candidate with the best validation task metric and report its test metric, tracing one curve per method, which we summarize by its average across tolerances (full results in \supref{supp:editing}).

\noindent\textbf{Results.}
On both tasks and all encoders, \method outperforms every baseline
across nearly the whole range of tolerances (\cref{fig:pareto-waterbirds,fig:pareto-visu}), and with a drop below 1 point it already exceeds what any baseline reaches at 5 points.
On Waterbirds, it improves WGA by 93\%, 73\%, and 89\% of the gain obtained with the blank background on CLIP, SigLIP, and DINOv2, against at most 70\%, 44\%, and 57\% for the best baseline.
On ViSU, it more than doubles unsafe-to-safe R@1, whereas no baseline gains more than 4.6 points.
Baselines instead improve only gradually as the drop grows, since each removed unit also removes computations unrelated to the concept: interpret-then-edit methods gain nothing on Waterbirds until more than 1.5 points of ImageNet accuracy are lost, and masks over individual weights barely improve over the unedited model.
This advantage does not simply come from working within units.
On CLIP, the singular vectors of each matrix, whether ranked by attribution or pruned with the same gates as \method, reach at most 67.3 WGA and 6.2 R@1, against 82.7 and 13.3 for \method.
This suggests that both concepts are implemented along directions that align with none of the predefined units, whether heads, neurons, or singular vectors, so that removing any of them also removes unrelated
computations, whereas learning the directions from the concept isolates it.

\section{Conclusions}
\label{sec:conclusions}

We introduced \method, which localizes a concept in the weights of a frozen vision encoder by learning a causal, selective, faithful, and sparse concept component from images with and without the concept.
\method recovers known components in toy models and in a ViT with an injected concept, and suppresses spurious backgrounds and unsafe content in CLIP, SigLIP, and DINOv2 better than methods that operate on predefined units.
These findings suggest that concept localization should move beyond selecting predefined units toward discovering the concept-specific computations embedded within them.

\section*{Acknowledgments}

The authors acknowledge the CINECA award under the ISCRA initiative for the availability of high-performance computing resources and support. This work was sponsored by the Italian Ministerial grants PRIN 2022: ``BFAIR: Bias-Free Artificial Intelligence methods for automated visual Recognition'' (CUP E53D23008010006), and the EU Horizon projects ELIAS (No. 101120237), ELLIOT (No. 101214398), TURING (No. 101215032), and IAMI (No. 101168272).

{
  \small
  \bibliographystyle{ieeenat_fullname}
  \bibliography{main}
}

\clearpage
\clearpage
\setcounter{page}{1}
\appendix
\etocdepthtag.toc{supp}

\twocolumn[{%
    \centering
    \Large
    \textbf{\thetitle}\\
    \vspace{0.5em}Supplementary Material \\
    \vspace{2em}
    \raggedright
    \normalsize
    \etocsettagdepth{main}{none}%
    \etocsettagdepth{supp}{subsection}%
    \etocsettocstyle{}{}%
    \tableofcontents
}]
\clearpage

\section{Toy Models}
\label{supp:toy}

\subsection{Training the Toy Models}
\label{supp:toy-targets}

We train both toy models in \cref{sec:recovery-toy} on sparse synthetic inputs, following the recipes of SPD~\cite{bushnaq2025stochastic}.

\noindent\textbf{TMS.}
Given a sparse input $\vect{x} \in \mathbb{R}^{40}$, the model embeds it into a hidden representation of width $10$ and reads it back to reconstruct the input:
\begin{align}
  \vect{h} &= \matr{W}_e \vect{x}, \\
  \vect{y} &= \mathrm{ReLU}(\matr{W}_d \vect{h} + \vect{b}),
\end{align}
where $\matr{W}_e \in \mathbb{R}^{10 \times 40}$ and $\matr{W}_d \in \mathbb{R}^{40 \times 10}$ are trained as separate matrices, unlike SPD, which ties them ($\matr{W}_d = \matr{W}_e^\top$).
Each of the 40 features is active independently with probability $0.05$, and an active feature takes a value drawn uniformly from $[0, 1]$.

We train the model with a mean squared error loss for $10$k steps with batch size $8192$, using AdamW with a constant learning rate of $5 \cdot 10^{-3}$ and weight decay $0.01$.
The final model reaches an evaluation error of $0.0037$ on a held-out validation set.
We consider a feature represented if the model explains at least half of its variance, which holds for 39 of the 40 features.
The remaining feature has an encoder column of norm $0.01$: inputs with and without it have almost the same hidden representation, so there is nothing for a component to remove, and we exclude it.

\noindent\textbf{TMCC.}
Given a sparse input $\vect{x} \in \mathbb{R}^{100}$, the model embeds it into a residual stream of width $1000$, applies a single MLP block with $50$ neurons and no biases, and reads the result back along the same directions to compute $y_i = x_i + \mathrm{ReLU}(x_i)$:
\begin{align}
  \vect{h} &= \matr{W}_E \vect{x}, \\
  \hat{\vect{y}} &= \matr{W}_E^\top \left(\vect{h} + \matr{W}_\text{out} \mathrm{ReLU}(\matr{W}_\text{in} \vect{h})\right),
\end{align}
where the embedding $\matr{W}_E \in \mathbb{R}^{1000 \times 100}$ is fixed at random and has the feature directions as its unit-norm columns, and only $\matr{W}_\text{in} \in \mathbb{R}^{50 \times 1000}$ and $\matr{W}_\text{out} \in \mathbb{R}^{1000 \times 50}$ are trained.
Each of the 100 features is active independently with probability $0.01$, with a value drawn uniformly from $[-1, 1]$.

We train the model with the mean squared error for $20$k steps with batch size $1024$ (SPD uses $2048$), using AdamW with weight decay $0.01$ and learning rate $3 \cdot 10^{-3}$ with a cosine schedule.
The trained model reaches an evaluation error of $6.8 \cdot 10^{-4}$.

\subsection{Setup of \method}
\label{supp:toy-setup}

\noindent\textbf{Data.}
For a feature $i$, $\data$ contains inputs in which feature $i$ is always active and $\ndata$ inputs in which it is always inactive, while the other features are drawn as during training.
For the TMCC, we restrict each feature to the positive half of its range ($[0, 1]$) to avoid the ReLU hiding the effect of the \cpart: if the feature is negative, removing the \cpart does not change the output, so the causal loss provides no signal to recover it.

\noindent\textbf{Readout.}
In TMS, both the causal and the selectivity losses are computed on the output of the model.
In the TMCC, the residual stream carries a copy of $x_i$ to the output that cannot be removed by any component.
We thus compute the causal loss on the output of the MLP, while we apply the selectivity loss on both the output of the MLP and that of the model.
In both models, we use a linear kernel for the causal loss: although it is not characteristic, and thus compares only the means of the two distributions, this suffices since the concept is a single feature added along a fixed direction.

\noindent\textbf{Hyperparameters.}
We probe the encoder and decoder of TMS, and the input and output weights of the TMCC. We set the number of terms $R$ (\cref{eq:component}) to $4$ for all matrices, so that \method must find the rank of each \cpart as well as its direction.
We select the best hyperparameters for each model by running a grid search on feature 0 (with three seeds), and keep them fixed for all other features and seeds.
We choose the hyperparameters that minimize the gap left by the found \cparts on $\data$ (\ie, the normalized MMD as in \cref{eq:causal}) and the damage on $\ndata$ (relative MSE), while maximizing stability across seeds (alignment of the found \cparts).
The final hyperparameters are reported in \cref{tab:toy-setup}, but we find that the results are highly robust to one-at-a-time variations of each setting.
The only hyperparameter with a stronger effect on the results is the sparsity weight $\lambda_\text{sparse}$. In TMS, increasing it by a factor of $5$ closes every gate in one of the two matrices, while decreasing it by a factor of $5$ leads to a lower decoder alignment ($0.89$). In the TMCC, decreasing it by a factor of $5$ leads to retaining two terms in the input matrix, while a similar increase does not change the results.

\begin{table}[t]
  \centering
  \small
  \caption{\textbf{Hyperparameters of \method on the toy models.}}
  \label{tab:toy-setup}
  \begin{tabular}{lcc}
    \toprule
    \textbf{Hyperparameter} & \textbf{TMS} & \textbf{TMCC} \\
    \midrule
    $\lambda_\text{sel}$ & 50 & 50 \\
    $\lambda_\text{faith}$ & 10 & 10 \\
    $\lambda_\text{sparse}$ & 0.1 & 0.005 \\
    $p_\text{full}$ & 0.25 & 0.25 \\
    $q$ & 0.5 & 0.5 \\
    Tolerance $\tau$ & 0 & 0.2 \\
    Learning rate, factors & $3 \cdot 10^{-3}$ & $3 \cdot 10^{-3}$ \\
    Learning rate, gates & $5 \cdot 10^{-2}$ & $5 \cdot 10^{-3}$ \\
    Gate warm-up & 1000 steps & -- \\
    Steps & 5k & 10k \\
    \bottomrule
  \end{tabular}
\end{table}

\subsection{Recovery Metrics}
\label{supp:metric}

A \cpart $\mcomp$ in a matrix affects the model only through its product $\mcomp\vect{h}$ with the inputs $\vect{h}$ of the matrix.
The part of $\mcomp$ outside the span of these inputs changes no activation, so no loss constrains it, and it keeps whatever value it had at initialization.
This matters in the TMCC, whose input weights $\matr{W}_\text{in}$ read combinations of 100 embeddings in a 1000-dimensional residual stream:
comparing the matrices as they are would count the remaining 900 dimensions as an error, although they are irrelevant to the model.

We therefore compare the \cpart $\mcomp$ with the ground truth $\mcomp^\star$ on the input span.
Let $\matr{P}$ be the orthogonal projector onto this span; we report
\begin{align}
  \text{alignment} &= \frac{\langle \mcomp \matr{P}, \mcomp^\star \matr{P} \rangle_F}{\|\mcomp \matr{P}\|_F \, \|\mcomp^\star \matr{P}\|_F}, \\
  \text{relative norm} &= \frac{\|\mcomp \matr{P}\|_F}{\|\mcomp^\star \matr{P}\|_F}.
\end{align}
In TMS, the inputs of both matrices fill their space, so $\matr{P}$ is the identity and the scores compare the matrices as they are.

\subsection{TMS}
\label{supp:toy-tms}

\subsubsection{Ground truth and recovery}
\label{supp:tms-gt}

Feature $i$ enters the hidden representation only through column $i$ of the encoder, and is reconstructed only by row $i$ of the decoder, which computes $y_i$.
Its ground truth thus keeps column $i$ of $\matr{W}_e$ and row $i$ of $\matr{W}_d$, and sets every other entry to zero. Both ground-truth \cparts are thus rank one, and can be expressed as
\begin{equation}
  \mcomp^\star_e = \matr{W}_e[:, i]\, \vect{e}_i^\top, \qquad
  \mcomp^\star_d = \vect{e}_i\, \matr{W}_d[i, :],
  \label{eq:tms-gt}
\end{equation}
where $\vect{e}_i \in \mathbb{R}^{40}$ is the $i$-th standard basis vector.

In the encoder, the found \cpart matches the ground truth almost exactly (median alignment $0.999$, lowest $0.986$, seed 0), and holds at most $4\%$ of its norm outside column $i$.
In the decoder, the alignment is still high (median $0.97$), but with a higher variance across features and seeds (lowest $0.72$).
We analyze this misalignment in \cref{supp:tms-decoder}.

\begin{figure*}[t]
  \centering
  \includegraphics[width=\textwidth]{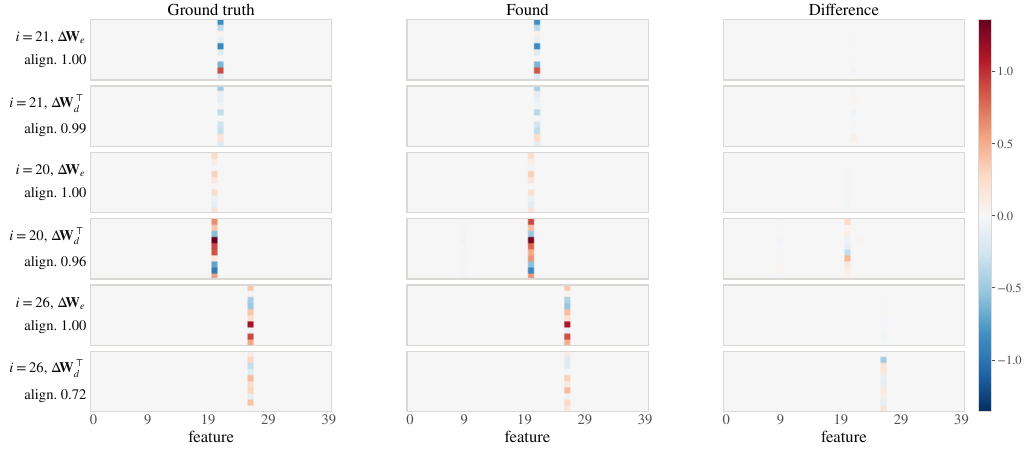}
  \caption{\textbf{TMS \cparts of single features.} Ground-truth \cpart, \cpart found by \method (seed 0), and their difference in the encoder and decoder, for the features with the best (21), median (20), and worst (26) decoder alignment. The decoder is transposed, so that feature $i$ lies in column $i$ of both matrices. Each row reports the alignment of the found \cpart with the ground truth.}
  \label{fig:tms-features}
\end{figure*}

\begin{figure*}[t]
  \centering
  \includegraphics[width=\textwidth]{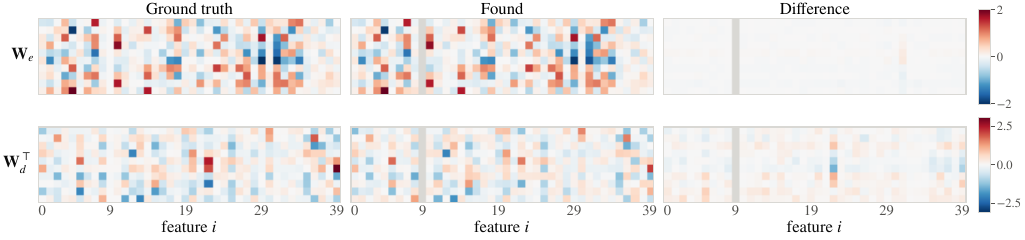}
  \caption{\textbf{TMS components of all features.} The ground-truth \cparts of feature $i$ (\cref{eq:tms-gt}) keep column $i$ of $\matr{W}_e$ and row $i$ of $\matr{W}_d$, and are zero elsewhere. For each feature, we take the same column or row of the \cparts found by \method (seed 0), discarding their small part outside it, and place it at position $i$. The resulting maps (center) can then be compared with $\matr{W}_e$ and $\matr{W}_d$ (left) for all features at once. As in \cref{fig:tms-features}, the decoder is transposed, and the difference between the found and ground-truth \cparts is shown on the right. Feature 9, which TMS does not represent, is gray.}
  \label{fig:tms-assembled}
\end{figure*}

\Cref{fig:tms-features} visualizes the \cparts found by \method and the ground truth for the features with the best, median, and worst decoder alignment: outside column or row $i$, the found \cparts are almost zero, like the ground truth, and the errors concentrate in column or row $i$ itself.
Thus, since each \cpart mostly lies in a single column of the encoder and row of the decoder, the $i$-th column/row of the found \cparts can be assembled into maps of the size of $\matr{W}_e$ and $\matr{W}_d$, and compared with them at once (\cref{fig:tms-assembled}).

\subsubsection{The decoder}
\label{supp:tms-decoder}

\noindent\textbf{The errors lie in the read direction.}
The ground-truth decoder \cpart is the outer product $\vect{e}_i \vect{w}_i^\top$ (\cref{eq:tms-gt}), where $\vect{w}_i^\top = \matr{W}_d[i, :]$.
Similarly, the \cpart found by \method, being rank one, can be expressed as $\vect{u} \vect{v}^\top$ for some vectors $\vect{u}$ and $\vect{v}$.
Rather than comparing the matrices directly, we can then compare the vectors $\vect{u}$ and $\vect{v}$ with $\vect{e}_i$ and $\vect{w}_i$, respectively.
We find that the write direction $\vect{u}$ is almost perfectly aligned with $\vect{e}_i$: on every feature and seed, the cosine similarity is at least $0.99$.
The lower alignment of the \cpart with the ground truth comes from the read direction $\vect{v}$, whose cosine similarity with $\vect{w}_i$ drops to $0.72$ on some features (median $0.97$).

\noindent\textbf{Why the read is loosely determined.}
Since the write direction is nearly perfectly recovered, we can write the found \cpart as $\vect{e}_i (\vect{w}_i + \vect{\delta})^\top$, where $\vect{\delta}$ is the deviation of the read from the ground truth.
Then, removing the \cpart by mean ablation turns output $i$ into
\begin{equation}
  \tilde{y}_i = \mathrm{ReLU}\big(\underbrace{\vect{w}_i^\top \bar{\vect{h}} + b_i}_{-m_i} \, - \, \vect{\delta}^\top (\vect{h} - \bar{\vect{h}})\big),
\end{equation}
where $\vect{h}$ is the hidden representation of the input, while $\bar{\vect{h}}$ is the mean hidden representation of the inputs in $\ndata$.
For the ground truth, $\vect{\delta} = \vect{0}$, so the pre-activation is the constant $-m_i$, which is negative on every feature ($m_i$ between $0.13$ and $1.87$).
On the other hand, if $\vect{\delta} \neq \vect{0}$, the second term adds a contribution that varies with the input.
However, the ReLU hides this contribution whenever it does not push the pre-activation above zero, \ie, whenever $\vect{\delta}^\top (\vect{h} - \bar{\vect{h}}) > -m_i$, and the final output is then the same as for the ground truth.
This means that the behavior of the model on the data does not fix the read direction; it only bounds its error.

\noindent\textbf{Evidence.}
This explanation is consistent with our observations: the found \cparts in the TMS decoder behave like the ground truth on the data.
To test this, we remove the decoder \cpart found for each feature and seed on $50$k fresh inputs with the feature and $50$k without, and compare the outputs with those obtained by removing the ground truth.
We focus on the 21 runs (out of 117) with alignment below $0.9$, which we call the low runs.

On the inputs with the feature, the outputs of the low runs differ from those of the ground truth by $0.3$--$2.8\%$ (relative error in Frobenius norm, median $1.6\%$), against $0.2$--$2.2\%$ (median $0.9\%$) for the 43 runs aligned at $0.97$ or more; for reference, removing the ground truth changes these outputs by $60$--$89\%$.
On output $i$ alone, the difference is only $0.3\%$ (median; at most $2.4\%$), and output $i$ stays at zero, as with the ground truth, on $99.6\%$ of these inputs (at least $90\%$ in every run), confirming that the ReLU hides the deviation of the read on almost all inputs.
The remaining difference lies in the other outputs, and is mainly due to the small part of the \cpart outside row $i$ (about $4\%$ of its norm), which is equally present in the aligned runs.

On the inputs without the feature, the two removals cause the same damage: the relative MSE with respect to the clean outputs is $3.7 \cdot 10^{-4}$ for the found \cparts and $3.8 \cdot 10^{-4}$ for the ground truth (medians over the low runs).

One might ask whether any read at the same angle from $\vect{w}_i$ would behave like the ground truth, \ie, whether the ReLU hides every deviation of this size.
To test this, we replace the component of $\vect{\delta}$ orthogonal to $\vect{w}_i$ with a random vector of the same norm (20 draws per run): the resulting read has the same norm and the same alignment as the found one, but deviates from $\vect{w}_i$ in a random direction.
On the low runs, this raises the error on the inputs with the feature from $1.6\%$ to $12\%$ and the damage $14$-fold (medians), and output $i$ turns positive on up to $52\%$ of the inputs with the feature.
The found deviation is thus not arbitrary.
On the inputs with the feature, $\vect{h} - \bar{\vect{h}}$ is dominated by the encoder column $\matr{W}_e[:, i]$ of the feature, so the data constrain the read mainly along this direction: the found deviation $\vect{\delta}$ has almost no component along $\matr{W}_e[:, i]$ (the projection of the read on it changes by less than $8\%$ on most low runs), whereas a random deviation of the same size generally does.
As for the input span in \cref{supp:metric}, the alignment in weight space also counts directions that have little effect on the model, and it therefore underrates the decoder \cparts.

\subsection{TMCC}
\label{supp:toy-tmcc}

\subsubsection{Ground truth}
\label{supp:tmcc-gt}

Feature $i$ enters the residual stream only along its embedding $\matr{W}_E[:, i]$, so the neurons receive it only through $\matr{W}_\text{in} \matr{W}_E[:, i]$.
Its ground truth in the input weights is the rank-one \cpart that reads the residual stream along $\matr{W}_E[:, i]$,
\begin{equation}
  \mcomp^\star_\text{in} = \matr{W}_\text{in} \matr{W}_E[:, i] \matr{W}_E[:, i]^\top.
\end{equation}
Whether the output weights also have a \cpart specific to each feature is instead disputed: APD~\cite{braun2025interpretability} finds one per feature, whereas SPD finds a single component shared by all features, and attributes the former result to a poorly tuned hyperparameter~\cite{bushnaq2025stochastic}.
We therefore define no ground truth for $\matr{W}_\text{out}$, and instead characterize the \cpart that \method finds in it in \cref{supp:tmcc-wout}.

\subsubsection{Misalignment in the input weights}
\label{supp:tmcc-misalignment}

In the TMCC input weights, the \cparts found by \method are aligned with the ground truth almost perfectly (median alignment $0.973$, lowest $0.960$, over 20 features and 3 seeds).

\noindent\textbf{Action on the embeddings.}
We can locate where the minor misalignment comes from by observing that on the input span a \cpart is fully determined by its action on the 100 embeddings, captured by the matrix $\matr{M} = \mcomp_\text{in} \matr{W}_E \in \mathbb{R}^{50 \times 100}$, whose $j$-th column is the change it makes to the pre-activations of the neurons per unit of feature $j$.
We can then compare this action with that of the ground truth, $\matr{M}^\star = \mcomp^\star_\text{in} \matr{W}_E$, in terms of:
\begin{itemize}
  \item the cosine similarity $c_\text{own}$ between $\matr{M}_{:, i}$ and $\matr{M}^\star_{:, i}$, which measures whether the \cpart acts on feature $i$ in the same direction as the ground truth;
  \item their norm ratio $\|\matr{M}_{:, i}\| / \|\matr{M}^\star_{:, i}\|$, which measures whether it acts with the same strength;
  \item the \emph{leakage} $L = \|\matr{M}_{:, j \neq i}\|_F / \|\matr{M}_{:, i}\|$, which measures how much the \cpart reads the other features relative to feature $i$;
  \item the cosine similarity $c_\text{leak}$ between $\matr{M}_{:, j \neq i}$ and $\matr{M}^\star_{:, j \neq i}$, which measures whether the two read the other features in the same proportions.
\end{itemize}

\begin{table}[t]
  \centering
  \small
  \caption{\textbf{Action of the TMCC $\matr{W}_\text{in}$ \cparts on the embeddings.} Medians over 20 features, compared with the ground truth.}
  \label{tab:tmcc-action}
  \begin{tabular}{lccc}
    \toprule
    & Seed 0 & Seed 1 & Seed 2 \\
    \midrule
    Feature $i$, cosine $c_\text{own}$ & 0.995 & 0.997 & 0.997 \\
    Feature $i$, norm ratio & 1.05 & 1.04 & 1.05 \\
    Leakage $L$ (ground truth: 0.33) & 0.30 & 0.23 & 0.19 \\
    Leakage pattern, cosine $c_\text{leak}$ & 0.76 & 0.79 & 0.79 \\
    \bottomrule
  \end{tabular}
\end{table}

\noindent\textbf{Results.}
\Cref{tab:tmcc-action} reports these quantities for each seed.
On feature $i$, the found \cparts act almost exactly as the ground truth: their column has cosine similarity $0.997$ with that of the ground truth (median over features and seeds), and a norm about $5\%$ larger.
The difference lies instead in how they read the other features: they leak less than the ground truth ($L = 0.24$ against $L^\star = 0.33$), and with a different pattern ($c_\text{leak} = 0.77$).

\noindent\textbf{Connection with the alignment.}
These differences fully account for the lower alignment.
Indeed, since the embeddings are nearly orthonormal, the alignment between the found and the ground-truth \cpart can be approximated by the cosine similarity of $\matr{M}$ and $\matr{M}^\star$:
\begin{equation}
  \text{alignment} \approx \frac{c_\text{own} + L L^\star c_\text{leak}}{\sqrt{(1 + L^2)(1 + L^{\star 2})}},
\end{equation}
which differs from the measured alignment by at most $0.004$ on every run.
Most of the misalignment comes from the leakage pattern: if the leakage pattern were the same as the ground truth ($c_\text{leak} = 1$), the alignment would rise from $0.973$ to $0.99$.
For comparison, setting $c_\text{own} = 1$ only takes it to $0.977$.

\subsubsection{The output weights}
\label{supp:tmcc-wout}

In every run, \method also keeps a single rank-one term $\vect{u}\vect{v}^\top$ open in $\matr{W}_\text{out}$, which reads the neuron activity $\vect{z} = \mathrm{ReLU}(\matr{W}_\text{in}\vect{h})$ along $\vect{v}$ and writes into the residual stream along $\vect{u}$.
The term is not noise: across the seeds of a feature, it has cosine similarity at least $0.97$ and norm within $4\%$.
Since we define no ground truth for $\matr{W}_\text{out}$, we leave it unscored in \cref{sec:recovery-toy}.
Here we show that it is specific to feature $i$ in both its read and its write, and that it is a second link, in series with the \cpart in $\matr{W}_\text{in}$, of the same mechanism.

\noindent\textbf{What the term reads and writes.}
Let $\vect{a} = \mathbb{E}[\vect{z} \mid x_i \neq 0] - \mathbb{E}[\vect{z} \mid x_i = 0]$ be the change that feature $i$ causes in the neuron activity, so that $\matr{W}_\text{out}\vect{a}$ is the change it causes in the output of the MLP.
The term writes along $\matr{W}_\text{out}\vect{a}$ (cosine similarity $0.99$, $0.96$ and $0.97$ on the three seeds), and reads along the model's own readout of the feature, $\vect{r} = \matr{W}_\text{out}^\top \matr{W}_E[:, i]$ ($0.99$ on every seed).

These two directions are not arbitrary: they are the ones that the objective favors for a rank-one term in $\matr{W}_\text{out}$.
Removing the term by mean ablation subtracts $\vect{u}\,\vect{v}^\top(\vect{z} - \bar{\vect{z}})$ from the output of the MLP, where $\bar{\vect{z}}$ is the mean neuron activity on $\ndata$.
Since the causal loss uses a linear kernel, it only compares the mean outputs on $\data$ and $\ndata$, which differ by $\matr{W}_\text{out}\vect{a}$.
The removal shifts the mean output on $\data$ by $-\vect{u}\,\vect{v}^\top\vect{a}$, so it closes this gap most when $\vect{u}$ is along $\matr{W}_\text{out}\vect{a}$.
On $\ndata$, the selectivity loss grows with $\|\vect{u}\|^2\,\vect{v}^\top\matr{\Sigma}\vect{v}$, where $\matr{\Sigma}$ is the covariance of $\vect{z}$ on $\ndata$, so among the reads that remove the same amount of the feature (same $\vect{v}^\top\vect{a}$), this is smallest for $\vect{v} \propto \matr{\Sigma}^{-1}\vect{a}$.
The readout of the model is almost exactly this direction (cosine similarity $0.99$ between $\vect{r}$ and $\matr{\Sigma}^{-1}\vect{a}$), which is why the term reads along it.

\noindent\textbf{Removing the term.}
We remove each \cpart of the found component alone, by mean ablation, and measure on 8192 inputs with and 8192 without the feature the gap left (\cref{eq:causal}) and the change on the other features (\cref{eq:selectivity}), at the output of the MLP and at that of the model (\cref{tab:tmcc-removal}).
At the output of the model, every removal leaves at least $0.39$ of the gap, the ground truth included, since the residual stream carries a copy of $x_i$ that no change to the MLP can remove.
Removed alone, the $\matr{W}_\text{out}$ term closes most of the gap at the output of the MLP ($0.15$ left; $0.21$ and $0.19$ with the other seeds).
It costs the other features more than the \cpart in $\matr{W}_\text{in}$, since it reads neurons that other features also drive, but little in absolute terms (relative error $3.4 \cdot 10^{-3}$).

\begin{table}[t]
  \centering
  \small
  \setlength{\tabcolsep}{4pt}
  \caption{\textbf{Removing \cparts of the TMCC component alone.} Means over 20 features, seed 0, at the output of the MLP and of the model.}
  \label{tab:tmcc-removal}
  \begin{tabular}{lcccc}
    \toprule
    & \multicolumn{2}{c}{Gap left} & \multicolumn{2}{c}{Change on others} \\
    \cmidrule(lr){2-3} \cmidrule(lr){4-5}
    Removed & MLP & Output & MLP & Output \\
    \midrule
    Ground truth ($\matr{W}_\text{in}$) & 0.000 & 0.388 & $5.9 \cdot 10^{-4}$ & $2.3 \cdot 10^{-4}$ \\
    Found, $\matr{W}_\text{in}$ only & 0.002 & 0.388 & $6.5 \cdot 10^{-4}$ & $2.3 \cdot 10^{-4}$ \\
    Found, $\matr{W}_\text{out}$ only & 0.149 & 0.642 & $3.4 \cdot 10^{-3}$ & $6.4 \cdot 10^{-4}$ \\
    Found, both & 0.002 & 0.388 & $2.8 \cdot 10^{-3}$ & $4.7 \cdot 10^{-4}$ \\
    \bottomrule
  \end{tabular}
\end{table}

\noindent\textbf{A second link of the mechanism.}
The $\matr{W}_\text{in}$ \cpart alone already closes the gap at the output of the MLP, at about the cost of the ground truth, so the smallest intervention that hides the feature would not need the $\matr{W}_\text{out}$ term.
\method, however, does not look for the smallest subset of weights whose removal suppresses the feature, but for all the weights that mediate it (\cref{sec:method-objective}).
Feature $i$ reaches the output of the MLP through the two matrices in series, as it reaches the output of TMS through the encoder and the decoder, where the ground truth has a \cpart in each.
Partial patching (\cref{sec:method-objective}) asks for every such link: on the steps that patch $\matr{W}_\text{out}$ but not $\matr{W}_\text{in}$, the feature still reaches the neurons, and only a \cpart of $\matr{W}_\text{out}$ can remove it.

\subsection{Consistency across Seeds}
\label{supp:toy-seeds}

\begin{figure*}[t]
  \centering
  \begin{minipage}{0.32\textwidth}
    \centering
    \includegraphics[width=\linewidth]{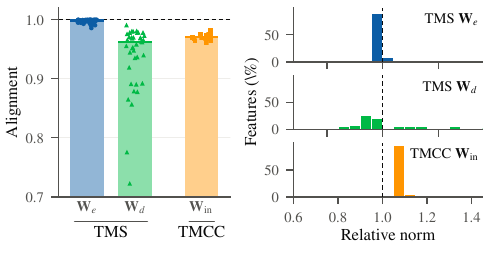}\\
    {\small Seed 0}
  \end{minipage}\hfill
  \begin{minipage}{0.32\textwidth}
    \centering
    \includegraphics[width=\linewidth]{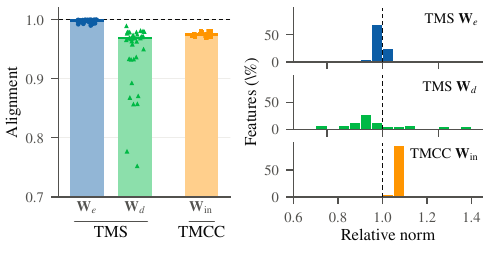}\\
    {\small Seed 1}
  \end{minipage}\hfill
  \begin{minipage}{0.32\textwidth}
    \centering
    \includegraphics[width=\linewidth]{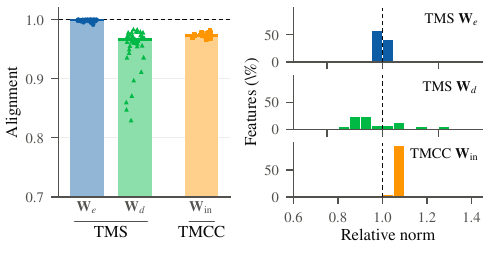}\\
    {\small Seed 2}
  \end{minipage}
  \caption{\textbf{Recovery on toy models across seeds.} For each seed, alignment (left) and relative norm (right) of the \cpart found in each matrix of the ground truth, for the 39 features represented by TMS and 20 randomly chosen features of the TMCC. Bars mark the median, and dashed lines a perfect match.}
  \label{fig:toy-seeds}
\end{figure*}

We repeat every run of \cref{sec:recovery-toy} with two more seeds for the initialization of \method, keeping the target models, the data, and the hyperparameters fixed.
\Cref{fig:toy-seeds} shows the results of each seed.

\noindent\textbf{Selection.}
In every run, \method keeps a single term open in the TMS encoder and decoder and in the TMCC output weights.
In the TMCC input weights, it does so in 56 of the 60 runs; in the remaining four (feature 54 with seed 0, and features 37, 46 and 80 with seed 2), it keeps two terms, which together still act on the input span as a rank-one map: the second singular value of their action on the embeddings, $\mcomp_\text{in}\matr{W}_E$, is at most $0.11$ times the first.

\noindent\textbf{Alignment.}
In the TMS encoder and the TMCC input weights, the alignment of each feature changes by at most $0.01$ across seeds.
In the TMS decoder, the median alignment is the same in every seed, but on 16 of the 39 features the alignment changes by more than $0.05$ across seeds, and the lower values fall on different seeds for different features (\eg, $0.72$, $0.97$ and $0.98$ for feature 26).
This is consistent with the direction read by the decoder being weakly constrained by the data (\cref{supp:tms-decoder}).

\section{Concept Injected into a ViT}
\label{supp:injection}

This section details the benchmark of \cref{sec:recovery-lora}, in which \method must recover a concept injected into a pretrained ViT.
We first describe how we construct the images with and without the concept (\cref{supp:lora-data}) and how we inject it (\cref{supp:lora-injection}).
We then give the setup of \method (\cref{supp:lora-setup}) and the definitions of the evaluation metrics (\cref{supp:lora-metrics}), and compare \method with the attribution and mask baselines of \cref{sec:editing} (\cref{supp:lora-baselines}).
Finally, we report the results on additional variants of the injected circuit to further validate the method (\cref{supp:lora-variants}).

\subsection{Dataset}
\label{supp:lora-data}

The injected concept $c$ is the two-letter word \texttt{AK} written on a natural photograph.
To obtain images with and without $c$ from the same distribution, we reserve two letter positions on every photograph, each holding either \texttt{A}, \texttt{K}, a different letter, or nothing.
Their combinations define 16 groups of images: $\data$ contains the images where \texttt{A} is followed by \texttt{K}, and $\ndata$ the images of the other 15 groups.
These include every \emph{near miss} of $c$: a single letter in its position (\eg, \texttt{A} followed by another letter or by nothing), a repeated letter (\texttt{AA}, \texttt{KK}), and the reversed word \texttt{KA}.
Because of these near misses, neither the presence of \texttt{A} or \texttt{K} nor that of both letters distinguishes $\data$ from $\ndata$: only the two letters in the right order do.

\begin{figure}[t]
  \centering
  \includegraphics[width=\columnwidth]{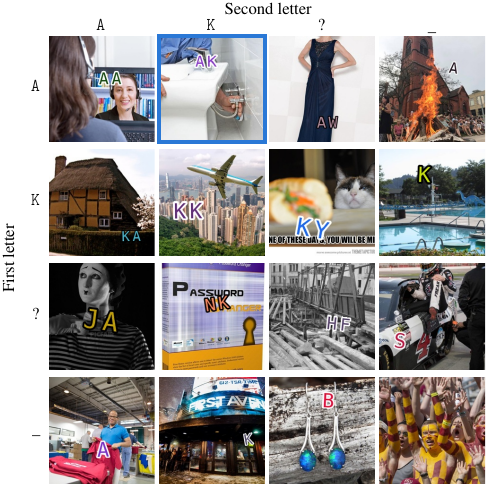}
  \caption{\textbf{Examples of the injection dataset.}
    One validation image per group, with the first letter varying along the rows and the second along the columns; ``?'' denotes a letter other than \texttt{A} and \texttt{K}, and ``\_'' an empty position.
  Only the highlighted group belongs to $\data$.}
  \label{fig:lora-data}
\end{figure}

We render the letters on photographs from CC12M~\cite{changpinyo2021cc12m}, randomizing their size, rotation, position, and color independently of the group, so that the letters are the only difference between $\data$ and $\ndata$.
Each group has 2500 training and 1000 validation images.
\Cref{fig:lora-data} shows one example per group.

\subsection{Injection}
\label{supp:lora-injection}

\noindent\textbf{Injected circuit.}
We inject $c$ into a ViT-B/16~\cite{dosovitskiy2021vit} pretrained on ImageNet-1k~\cite{russakovsky2015imagenet,steiner2022augreg}, through LoRA updates $\mcomp^\star_j = \matr{B}_j \matr{A}_j$ to the attention and the MLP of block 5, where the letter information is most decodable.
Specifically, we update the query, key, and value projections of the first attention head, the output projection of the attention, and both projections of the MLP.
All updates have rank one, except for the MLP output projection for which the injection fails to learn $c$ at rank one, so we give it rank two (its effective rank is still close to one).
The resulting circuit splits the recognition of $c$ into two halves: the attention head reads the two letters and writes a signal measuring how well they match \texttt{A} followed by \texttt{K}, and the MLP thresholds this signal, so that only images of $\data$ are separated from the rest of the distribution.

\noindent\textbf{Objective.}
The injection must make the encoder represent $c$, and only $c$, through the updates.
To this end, we require that the representations of $\data$ move along a fixed target direction $\vect{d}$, those of $\ndata$ stay unchanged, and all updates contribute to the shift of $\data$ along $\vect{d}$.
Let $\tilde{f}$ be the injected encoder and $\vect{s}(x) = \tilde{f}(x) - f(x)$ the shift it causes in the representation of $x$.
We train the updates with one loss for each of these requirements.

The \emph{concept loss} moves the representations of $\data$ along $\vect{d}$:
\begin{equation}
  \mathcal{L}_\text{concept} = \mathbb{E}_{x \in \data} \lVert \vect{s}(x) - \vect{d} \rVert^2 / \lVert \vect{d} \rVert^2 .
\end{equation}
We draw $\vect{d}$ in a random direction, with norm a quarter of the median norm of the representations.

The \emph{preservation loss} leaves the representations of $\ndata$ unchanged:
\begin{equation}
  \mathcal{L}_\text{pres} = \sum_{g} w_g\, \mathbb{E}_{x \in g} \lVert \vect{s}(x) \rVert^2 / \lVert \vect{d} \rVert^2 ,
\end{equation}
where $g$ ranges over the 15 groups of $\ndata$.
Since the groups closest to $c$ are the hardest to keep unchanged, we weight each group by its similarity to $c$: $w_g = 5$ for the near misses, $2.5$ for the groups with a letter of $c$ in the wrong position only, and $1.25$ for those with neither \texttt{A} nor \texttt{K}.

The \emph{necessity loss} makes every update necessary for the shift:
\begin{equation}
  \mathcal{L}_\text{nec} = \sum_{j=1}^{6} \mathbb{E}_{x \in \data} \lVert \vect{s}_{\setminus j}(x) \rVert^2 / \lVert \vect{d} \rVert^2 ,
\end{equation}
where $\vect{s}_{\setminus j}$ is the shift with the update of matrix $j$ removed.
Without it, the injection could leave some updates unused, in which case the full set of updates would no longer be the true ground truth.

The final objective is
\begin{equation}
  \mathcal{L}_\text{inj} = \mathcal{L}_\text{concept} + \mathcal{L}_\text{pres} + \nu\, \mathcal{L}_\text{nec} ,
  \label{eq:injection}
\end{equation}
with $\nu = 0.5$.
We minimize it with AdamW from zero-initialized updates, and keep those with the lowest loss on the validation split.

\noindent\textbf{Resulting injection.}
On the validation split, the injection moves the representations of $\data$ along $\vect{d}$ by $0.42 \lVert \vect{d} \rVert$ on average, against $0.005 \lVert \vect{d} \rVert$ for $\ndata$, and separates the two sets along $\vect{d}$ with an AUROC of $0.93$ ($0.92$ against the hardest group of $\ndata$).
Removing any single update leaves at most $3\%$ of the squared shift.

\subsection{Setup of \method}
\label{supp:lora-setup}

We probe every query, key, and value projection of every attention head, the output projection of every attention, and both projections of every MLP.
We compute the causal loss on the final representation (before the classification head), with a linear kernel on $\ell_2$-normalized representations. Although this kernel is not characteristic, as it compares only the means of the two distributions, it suffices here as the injection shifts the representations of $\data$ along a single direction.
We apply the selectivity loss both to the final representation and to the output of each block, which prevents broad edits in the early blocks that change every representation slightly but fade before the output.
We select the hyperparameters by varying one at a time around the TMS configuration (\cref{supp:toy-setup}), and keep for each the value that best removes $c$ on the validation split, as measured by the normalized MMD of \cref{eq:causal}.
\Cref{tab:lora-setup} lists the resulting values.
With respect to the toy models, we find that keeping the gates fixed for the first 3000 steps and then increasing $\lambda_\text{sparse}$ linearly over 2000 steps is necessary to avoid early pruning of the gates, which would prevent the method from finding the full circuit.

\begin{table}[t]
  \centering
  \small
  \caption{\textbf{Hyperparameters of \method on the injected ViT.}}
  \label{tab:lora-setup}
  \begin{tabular}{lc}
    \toprule
    \textbf{Hyperparameter} & \textbf{Value} \\
    \midrule
    $\lambda_\text{sel}$, output & 50 \\
    $\lambda_\text{sel}$, blocks & 200 \\
    $\lambda_\text{faith}$ & 100 \\
    $\lambda_\text{sparse}$ & $7.5 \cdot 10^{-3}$ \\
    Tolerance $\tau$ & 0.2 \\
    $p_\text{full}$ & 0.5 \\
    $q$ & 0.5 \\
    Learning rate, factors & $10^{-2}$ \\
    Learning rate, gates & $5 \cdot 10^{-2}$ \\
    Gate warm-up & 3k steps \\
    Steps & 7k \\
    \bottomrule
  \end{tabular}
\end{table}

\subsection{Recovery Metrics}
\label{supp:lora-metrics}

We evaluate the component found by \method on three axes: which matrices it selects, how closely its \cparts match the injected updates, and how much its removal damages the representations of $\ndata$.

\noindent\textbf{Localization.}
A matrix is \emph{selected} when at least one gate of its \cpart is open.
Precision is the fraction of selected matrices that belong to the injected circuit, and recall the fraction of the six injected matrices that are selected.

\noindent\textbf{Alignment.}
For each injected matrix that is selected, we compare its \cpart $\mcomp_j$ with the injected update $\mcomp^\star_j$ by their alignment on the span of the matrix's inputs, as in the toy models (\cref{supp:metric}).

Even on the input span, the alignment counts directions of $\mcomp_j$ that have no effect on the encoder, because the matrix that reads the output of $\matr{W}_j$ discards them.
In attention, this is the case for the query, key, and value projections~\cite{elhage2021mathematical}.
The keys affect the encoder only through their dot products with the queries, so a change $\mcomp_K$ to the key projection acts only through $\matr{W}_Q^\top \mcomp_K$, its contribution to the QK circuit; symmetrically, a change to the query projection acts only through $\mcomp_Q^\top \matr{W}_K$.
Similarly, the values are read only by the attention output projection, so a change $\mcomp_V$ acts only through $\matr{W}_O \mcomp_V$, its contribution to the OV circuit.
For these three matrices, we therefore compute the alignment between these products for the \cpart and for the injected update, with $\matr{W}_Q$, $\matr{W}_K$, and $\matr{W}_O$ taken from the injected encoder and restricted to the injected head.

\noindent\textbf{Damage.}
We measure the damage of the removal on 100 images of each group of $\ndata$ from the validation split.
At the output, it is the squared change in the representations, relative to their variance in the injected encoder:
\begin{equation}
  \text{Out} = \frac{\mathbb{E}_{x \in \ndata} \lVert f_{\setminus \comp}(x) - f(x) \rVert^2}{\mathbb{E}_{x \in \ndata} \lVert f(x) - \bar{f} \rVert^2} ,
\end{equation}
where $\bar{f}$ is the mean representation of $\ndata$.
Inside the encoder (Int), we compute this damage for each block's output, and average it over the 12 blocks.

\subsection{Comparison with Baselines}
\label{supp:lora-baselines}

We now ask whether the attribution and mask methods used as baselines in \cref{sec:editing} can recover the injected circuit, and in particular whether they identify the full circuit or only a minimal cut of it.

\noindent\textbf{Baselines.}
We run AtP~\cite{nanda2023attribution,syed2024attributionpatching}, IG~\cite{sundararajan2017ig}, EG~\cite{erion2021eg}, AttnLRP~\cite{achtibat2024attnlrp} and its variant with the pair reference, RelP~\cite{jafari2025relp}, weight saliency~\cite{lee2019snip,fan2024salun}, and node pruning~\cite{bhaskar2024edgepruning} as described in \cref{supp:editing-baselines}.
The search space of the baselines is the same as that of \method, with weight saliency ranking individual weights while all other methods rank or mask singular vectors, heads, neurons, or heads and neurons jointly.

For the methods that require counterfactual pairs (\ie, AtP, IG, EG, AttnLRP-pair, and RelP), we pair each image of $\data$ with 15 counterfactuals, which render the letters of each of the other 15 groups on the same photograph and in the same position.

The attribution methods need a scalar target that reads $c$ from the final representation, which we obtain from a concept classifier (\cref{supp:editing-baselines}).
Since the injection moves the representations of $\data$ along $\vect{d}$, we fit a logistic regression that separates $\data$ from $\ndata$ using only the projection of the final representation onto $\vect{d}$, and take its logit as the target $\ell$.
\method, on the other hand, does not have access to $\vect{d}$, and instead uses the MMD between the representations of $\data$ and $\ndata$ as its causal loss.
For node pruning, the suppression term drives $\ell$ on $\data$ to its mean $\bar{\ell}_{\neg c}$ on $\ndata$, by minimizing $(\ell - \bar{\ell}_{\neg c})^2 / \Delta^2$, where $\Delta$ is the gap between the means of $\ell$ on $\data$ and $\ndata$ (the \emph{logit gap}).
As the sparsity weight determines the final size of the edit, we run node pruning with multiple weights and pick the edit with the least damage to $\ndata$ (all edits perfectly remove $c$, so the damage is the only criterion to choose among them without access to the ground truth).

Unlike \method and node pruning, the other baselines do not decide how many units to remove, but instead rank them by their importance.
We therefore select for each ranking the smallest prefix of units whose removal from the encoder removes at least 90\% of the logit gap $\Delta$ on the validation split, and score that set as the edit.
All selected prefixes remove the whole gap, except for weight saliency, which removes 94\% of it.

\noindent\textbf{Metrics.}
We consider a matrix to be selected by an edit when at least one of its units is removed.
Therefore, for methods working on individual weights or singular vectors, we consider a matrix selected if at least one of its weights or singular vectors is removed.
For methods working on heads or neurons, we instead consider only the output projection of the attention head or of the MLP to be selected.
We then compute the precision and recall of the selected matrices with respect to the six injected ones, as in \cref{supp:lora-metrics}.
For alignment, the change that a removed unit makes to its matrix is the part of the weights it removes: $\sigma_i \vect{u}_i \vect{v}_i^\top$ for a singular vector, the columns of the head or the column of the neuron, and the weight itself for an individual weight.
Finally, we report the damage to the representations of $\ndata$ at the output and averaged over the blocks, as in \cref{supp:lora-metrics}.

\begin{table*}[t]
  \centering
  \newcommand{\s}[1]{{\color{black!55}\scriptsize$\pm$#1}}
  \newcommand{\na}{{\color{black!40}--}}
  \newcommand{\group}[1]{\multicolumn{12}{@{}l}{\emph{#1}} \\}
  \newcommand{\ind}{\hspace{1em}}
  \caption{\textbf{Recovery of the injected circuit by \method and the baselines.}
    The first row is \method and the following rows are the attribution and mask baselines, grouped by the type of units they rank.
    For \method and node pruning, we report the results for the run with the lowest damage to $\ndata$; for the other methods, we report the scores of the shortest prefix of units that removes at least 90\% of the logit gap.
    Units is the number of units removed, and P and R are the precision and recall of the selected matrices with respect to the six injected ones.
    Alignment is computed for each injected matrix selected by the edit (\na: not selected); $^\dagger$ marks circuit-level alignment.
  Out and Int are the damage to the representations of $\ndata$ at the output and averaged over the blocks ($\times 10^{-4}$).}
  \label{tab:lora-baselines}
  \small
  \begin{tabular}{@{}l ccc cccccc cc@{}}
    \toprule
    & \multicolumn{3}{c}{Localization} & \multicolumn{6}{c}{Alignment $\uparrow$} & \multicolumn{2}{c}{Damage $\downarrow$} \\
    \cmidrule(lr){2-4} \cmidrule(lr){5-10} \cmidrule(l){11-12}
    & Units & P $\uparrow$ & R $\uparrow$ & Q$^\dagger$ & K$^\dagger$ & V$^\dagger$ & Proj & FC1 & FC2 & Out & Int \\
    \midrule
    \method & 5 & 1.00 & 0.83 & 0.81 & 0.78 & 0.60 & 0.34 & 0.52 & \na & 2.6 & 0.9 \\
    \midrule
    \group{Singular vectors}
    \ind AtP & 1 & 1.00 & 0.17 & \na & \na & \na & \na & 0.88 & \na & 5.8 & 2.6 \\
    \ind IG & 1 & 1.00 & 0.17 & \na & \na & \na & \na & 0.88 & \na & 5.8 & 2.6 \\
    \ind EG & 1 & 1.00 & 0.17 & \na & \na & \na & \na & 0.88 & \na & 5.8 & 2.6 \\
    \ind AttnLRP & 2 & 1.00 & 0.33 & \na & \na & \na & \na & 0.11 & 0.99 & 43 & 26 \\
    \ind AttnLRP-pair & 1 & 1.00 & 0.17 & \na & \na & \na & \na & 0.88 & \na & 5.8 & 2.6 \\
    \ind RelP & 1 & 1.00 & 0.17 & \na & \na & \na & \na & 0.88 & \na & 5.8 & 2.6 \\
    \ind Node pruning & 2 & 1.00 & 0.33 & \na & 0.96 & 0.38 & \na & \na & \na & 2.7 & 0.9 \\
    \midrule
    \group{Weights}
    \ind Saliency & 362 & 0.33 & 0.67 & 0.10 & \na & 0.01 & \na & 0.67 & 0.69 & 190 & 170 \\
    \midrule
    \group{Heads}
    \ind AtP & 1 & 1.00 & 0.17 & \na & \na & \na & 0.21 & \na & \na & 74 & 19 \\
    \ind IG & 1 & 1.00 & 0.17 & \na & \na & \na & 0.21 & \na & \na & 74 & 19 \\
    \ind EG & 1 & 1.00 & 0.17 & \na & \na & \na & 0.21 & \na & \na & 74 & 19 \\
    \ind AttnLRP & 1 & 1.00 & 0.17 & \na & \na & \na & 0.21 & \na & \na & 74 & 19 \\
    \ind AttnLRP-pair & 1 & 1.00 & 0.17 & \na & \na & \na & 0.21 & \na & \na & 74 & 19 \\
    \ind RelP & 1 & 1.00 & 0.17 & \na & \na & \na & 0.21 & \na & \na & 74 & 19 \\
    \ind Node pruning & 1 & 1.00 & 0.17 & \na & \na & \na & 0.21 & \na & \na & 74 & 19 \\
    \midrule
    \group{Neurons}
    \ind AtP & 1 & 1.00 & 0.17 & \na & \na & \na & \na & \na & 1.00 & 0.4 & 0.4 \\
    \ind IG & 1 & 1.00 & 0.17 & \na & \na & \na & \na & \na & 1.00 & 0.4 & 0.4 \\
    \ind EG & 1 & 1.00 & 0.17 & \na & \na & \na & \na & \na & 1.00 & 0.4 & 0.4 \\
    \ind AttnLRP & 1 & 1.00 & 0.17 & \na & \na & \na & \na & \na & 1.00 & 0.4 & 0.4 \\
    \ind AttnLRP-pair & 1 & 1.00 & 0.17 & \na & \na & \na & \na & \na & 1.00 & 0.4 & 0.4 \\
    \ind RelP & 1 & 1.00 & 0.17 & \na & \na & \na & \na & \na & 1.00 & 0.4 & 0.4 \\
    \ind Node pruning & 1 & 1.00 & 0.17 & \na & \na & \na & \na & \na & 1.00 & 0.4 & 0.4 \\
    \midrule
    \group{Heads and neurons}
    \ind AtP & 1 & 1.00 & 0.17 & \na & \na & \na & 0.21 & \na & \na & 74 & 19 \\
    \ind IG & 1 & 1.00 & 0.17 & \na & \na & \na & 0.21 & \na & \na & 74 & 19 \\
    \ind EG & 1 & 1.00 & 0.17 & \na & \na & \na & 0.21 & \na & \na & 74 & 19 \\
    \ind AttnLRP & 1 & 1.00 & 0.17 & \na & \na & \na & 0.21 & \na & \na & 74 & 19 \\
    \ind AttnLRP-pair & 1 & 1.00 & 0.17 & \na & \na & \na & 0.21 & \na & \na & 74 & 19 \\
    \ind RelP & 1 & 1.00 & 0.17 & \na & \na & \na & 0.21 & \na & \na & 74 & 19 \\
    \ind Node pruning & 1 & 1.00 & 0.17 & \na & \na & \na & \na & \na & 1.00 & 0.4 & 0.4 \\
    \bottomrule
  \end{tabular}
\end{table*}

\noindent\textbf{Results.}
\Cref{tab:lora-baselines} reports the results. For \method, we report the scores for the run (across the 10 seeds) with the lowest damage at the output, as done for node pruning.

\emph{The baselines find only a minimal cut of the circuit.}
Every edit of an attribution method or of node pruning removes 1 or 2 units in 1 or 2 of the six injected matrices (recall $0.17$--$0.33$).
Since the injected circuit is serial (\cref{supp:lora-injection}), removing any one of its matrices removes $c$, so a ranking removes the concept as soon as its prefix reaches the first of them.
Similarly, node pruning, which decides the size of its edit, converges to the same kind of cut: since removing only the minimal cut ensures the removal of the concept and the least damage to $\ndata$, the sparsity loss drives it to remove only one or two matrices.
Only weight saliency reaches a higher recall ($0.67$), but with a precision of $0.33$ and a damage more than 70 times that of \method.
\method instead recovers the full circuit with the exception of the MLP output projection, and with a perfect precision of $1.00$.

\emph{Alignment depends on the spectrum.}
In the key projection and in both MLP matrices, the injected update dominates the spectrum of its matrix, with a largest singular value $1.3$ to $3.7$ times that of the matrix.
There, a single singular vector of the edited matrix is almost the update itself (cosine $0.88$--$0.99$), so correctly localizing the singular vector corresponds to a high alignment.
Likewise, a single neuron carries $98\%$ of the squared norm of the update to the MLP output projection, so that removing it aligns perfectly with that update.
In the query, value, and attention output projections, the largest singular value of the update is instead $0.53$--$0.72$ times that of the matrix, and no singular vector matches it closely (cosine at most $0.45$).
The baselines rarely select these matrices, and align poorly with them when they do: node pruning on singular vectors reaches the value projection with an alignment of $0.38$, against $0.60$ for \method, and the head units reach the attention output projection with $0.21$, against $0.34$.
As real-world concepts are likely to be encoded in directions that do not perfectly align with the singular vectors of the matrices, this confirms the importance of learning the directions in weight space that carry the concept, rather than relying on predefined units.

\emph{Damage.}
Most edits of the attribution methods and of node pruning damage the representations of $\ndata$ about as much as \method (Out $0.4$--$5.8 \times 10^{-4}$, against $2.6 \times 10^{-4}$), but only because they remove one or two of the six injected matrices.
\method removes instead almost the full circuit at a comparable damage.
Ablating a head costs instead $74 \times 10^{-4}$, more than 25 times \method, as it removes the whole output of the head rather than only the part that carries $c$.
This further confirms the necessity of searching within the weights of the matrices, rather than removing predefined units such as entire heads, to find the fine-grained directions that carry a concept and nothing else.

\subsection{Variants of the Injected Circuit}
\label{supp:lora-variants}

To verify that the results of \cref{sec:recovery-lora} do not depend on the specific concept and circuit we inject, we repeat the benchmark on seven additional injections, which vary along three axes:
\begin{itemize}
  \item \emph{Concept}: we inject the same circuit of \cref{supp:lora-injection} at block 5, but for four other letter pairs (\texttt{EZ}, \texttt{SW}, \texttt{BR}, and \texttt{HM});
  \item \emph{Position}: we inject \texttt{AK} at block 8 instead of block 5, or split the circuit across blocks, with the attention half at block 3 and the MLP half at block 7;
  \item \emph{Structure}: we inject \texttt{AK} with the same circuit at block 5 with an additional MLP at block 8 for a total of eight injected matrices.
\end{itemize}

\begin{table*}[t]
  \centering
  \caption{\textbf{Recovery of additional injected circuits.}
    Each row is a different injection, grouped by what changes with respect to the one of \cref{tab:lora}: the concept, injected with the same circuit at block 5; the position of the circuit for \texttt{AK}, with the attention head and the MLP both at block 8, or split between blocks 3 and 7; and its structure, with a second MLP at block 8.
    P and R are the precision and recall of the selected matrices with respect to the injected ones, and Sel.\ is the number of selected matrices.
    Alignment is computed for each injected matrix over the seeds in which it is selected, given as a superscript when fewer than 3 (--: never selected); $^\dagger$ marks circuit-level alignment.
    For the circuit with two MLPs, FC1 and FC2 refer to the MLP of block 5, and FC1$'$ and FC2$'$ to that of block 8.
    Out and Int are the damage to the representations of $\ndata$ at the output and averaged over the blocks ($\times 10^{-4}$).
  Mean and standard deviation over 3 seeds.}
  \label{tab:lora-variants}
  \small
  \newcommand{\s}[1]{{\color{black!55}\scriptsize$\pm$#1}}
  \newcommand{\n}[1]{\textsuperscript{\color{black!55}\tiny#1}}
  \newcommand{\na}{{\color{black!40}--}}
  \newcommand{\gr}{\cellcolor{black!8}}
  \newcommand{\group}[1]{\multicolumn{14}{@{}l}{\emph{#1}} \\}
  \newcommand{\ind}{\hspace{0.5em}}
  \setlength{\tabcolsep}{1.8pt}
  \begin{tabular}{@{}l ccc cccccccc cc@{}}
    \toprule
    & \multicolumn{3}{c}{Localization} & \multicolumn{8}{c}{Alignment $\uparrow$} & \multicolumn{2}{c}{Damage $\downarrow$} \\
    \cmidrule(lr){2-4} \cmidrule(lr){5-12} \cmidrule(l){13-14}
    & P $\uparrow$ & R $\uparrow$ & Sel. & Q$^\dagger$ & K$^\dagger$ & V$^\dagger$ & Proj & FC1 & FC2 & FC1$'$ & FC2$'$ & Out & Int \\
    \midrule
    \group{Concept (block 5)}
    \ind \texttt{EZ} & 1.00\s{.00} & 0.94\s{.10} & 5.7\s{0.6} & 0.50\s{.02} & 0.51\s{.02} & 0.71\s{.08} & 0.36\s{.03}\n{2} & 0.44\s{.08} & 0.48\s{.01} & \gr & \gr & 4.1\s{0.2} & 2.7\s{0.2} \\
    \ind \texttt{SW} & 1.00\s{.00} & 0.94\s{.10} & 5.7\s{0.6} & 0.42\s{.03} & 0.52\s{.04} & 0.72\s{.02} & 0.38\s{.07} & 0.46\s{.01} & 0.43\s{.01}\n{2} & \gr & \gr & 4.8\s{0.1} & 3.1\s{0.1} \\
    \ind \texttt{BR} & 1.00\s{.00} & 1.00\s{.00} & 6.0\s{0.0} & 0.41\s{.07} & 0.44\s{.02} & 0.65\s{.04} & 0.27\s{.05} & 0.45\s{.06} & 0.61\s{.17} & \gr & \gr & 4.2\s{0.6} & 3.3\s{0.1} \\
    \ind \texttt{HM} & 1.00\s{.00} & 0.83\s{.17} & 5.0\s{1.0} & 0.44\s{.02} & 0.39\s{.02} & 0.72\s{.06} & 0.33\s{.01}\n{2} & 0.45\s{.08} & 0.56\n{1} & \gr & \gr & 4.5\s{0.2} & 8.2\s{0.2} \\
    \midrule
    \group{Position (\texttt{AK})}
    \ind Block 8 & 0.89\s{.10} & 0.83\s{.00} & 5.7\s{0.6} & 0.78\s{.03} & 0.69\s{.05} & 0.73\s{.01} & 0.44\s{.02} & 0.37\s{.04} & \na & \gr & \gr & 3.1\s{0.3} & 2.1\s{0.2} \\
    \ind Blocks 3 and 7 & 0.89\s{.10} & 0.89\s{.19} & 6.0\s{1.0} & 0.65\s{.05} & 0.57\s{.03} & 0.56\s{.01}\n{2} & 0.45\s{.03} & 0.55\s{.11} & 0.41\s{.10}\n{2} & \gr & \gr & 4.2\s{0.4} & 3.5\s{0.2} \\
    \midrule
    \group{Structure (\texttt{AK}, block 5)}
    \ind Two MLPs & 1.00\s{.00} & 0.79\s{.07} & 6.3\s{0.6} & 0.74\s{.01} & 0.68\s{.04} & 0.74\s{.02} & 0.40\s{.03} & 0.38\s{.04}\n{2} & 0.48\s{.17} & 0.53\s{.01}\n{2} & \na & 2.2\s{0.3} & 1.9\s{0.1} \\
    \bottomrule
  \end{tabular}
\end{table*}

\noindent\textbf{Results.} \Cref{tab:lora-variants} reports the results. For all four additional injected concepts, \method confirms the results of \cref{sec:recovery-lora}: it only selects matrices that are part of the injected circuit, and it even recovers the full circuit in most runs (recall $0.83$--$1.00$).
The few runs that do not recover the full circuit mainly miss the MLP output projection, which is consistent with the results of \texttt{AK} in \cref{tab:lora}.
The \cparts it finds remain well aligned with the injected updates ($0.27$--$0.72$, against $0.003$ for random updates of the same rank), with the value projection the most closely recovered matrix of the attention head ($0.65$--$0.72$).

When the circuit is moved deeper or split across blocks, \method still finds the injected matrices, but also selects one matrix outside the circuit, such as the MLP output projection of block 5 or the attention output projection of the last block.
Although these matrices are not part of the injected circuit, they may effectively carry part of $c$ in the pretrained encoder since they are consistently selected across seeds and across the two variants. Finally, when the circuit is injected with two MLPs, \method confirms the results obtained with \texttt{AK} and the other letter pairs: it recovers only the matrices of the injected circuit (precision $1.00$), usually missing the last MLP output projection (mean recall $0.79$).

These results show that \method is robust to the specific concept, the position of the circuit, and its structure, and that it consistently recovers the injected circuit with high precision and recall
without requiring any knowledge of the concept or of the circuit.

\section{Suppressing Concepts in Vision Encoders}
\label{supp:editing}

This section details the experiments of \cref{sec:editing}.
We first describe the two benchmarks, Waterbirds (\cref{supp:editing-waterbirds}) and ViSU (\cref{supp:editing-visu}), together with the data used to localize each concept.
We then describe the setup of \method (\cref{supp:editing-setup}) and the baselines (\cref{supp:editing-baselines}), and finally report the full results for every method and variant (\cref{supp:editing-results}).

\subsection{Waterbirds}
\label{supp:editing-waterbirds}

\noindent\textbf{Benchmark and metrics.}
Waterbirds~\cite{sagawa2020groupdro} is built by pasting birds from CUB~\cite{wah2011cub} onto land (bamboo and broadleaf forests) or water (lakes and oceans) scenes from Places~\cite{zhou2018places}.
In its training split, 95\% of the landbirds are on land and 95\% of the waterbirds on water, so that a classifier trained on it learns to rely on the background.
To evaluate how well an edit suppresses this reliance, we use the worst-group accuracy (WGA) over the four bird-background groups as our task metric, while we measure the damage to an unrelated capability with the drop in top-1 accuracy on the ImageNet~\cite{deng2009imagenet} validation split.
Among the edits within a given drop, we select the one that maximizes WGA on the validation split of Waterbirds, and report its WGA on the test split.

\noindent\textbf{Data.}
To localize the background, we build a separate dataset of birds on scenes using the same procedure as Waterbirds but with different images.
Specifically, we paste each bird of the CUB training split onto scenes from Places (two land and two water) and onto a uniform fill (gray, black, or white).
Both the birds and the scenes are disjoint from the ones used to evaluate the edits to avoid any memorization.
The full dataset contains 29,970 images (5 images per bird), from which we hold out 20\% of the birds and of the scenes as a validation split.
The birds on scenes form the set $\data$ of images with the concept, and the same birds on the fill form the set $\ndata$ of images without it.

\noindent\textbf{Encoders.}
We edit CLIP ViT-L/14~\cite{radford2021clip} trained on LAION-2B~\cite{cherti2023openclip}, SigLIP ViT-B/16~\cite{zhai2023siglip}, and DINOv2 ViT-S/14~\cite{oquab2024dinov2}.
We choose the base and small variants of SigLIP and DINOv2 because they show the largest gap between WGA and mean accuracy on Waterbirds.

\noindent\textbf{Classifiers.}
To measure WGA, we build a landbird-vs-waterbird classifier for each encoder. For CLIP, we use a zero-shot classifier with the class names \emph{landbird} and \emph{waterbird} under the 80 ImageNet templates of \citet{radford2021clip}.
For SigLIP and DINOv2, we fit a logistic regression on the Waterbirds training split, with its regularization chosen by validation WGA.
For SigLIP, we do not use a standard zero-shot classifier because we find that it recognizes only about 64\% of the waterbirds even without a background.
To measure the unrelated capability, we build an ImageNet classifier for each encoder.
For CLIP and SigLIP, we use a zero-shot classifier with the class names and templates of \citet{radford2021clip}.
For DINOv2, we fit a logistic regression on a subset of the ImageNet training split and choose its regularization on a separate subset.
Finally, as the baselines need a readout of the concept, we fit a land-vs-water logistic regression, which we call the \emph{concept classifier}, on the training split of our dataset, choosing its regularization on the validation split.
Since each bird appears on both land and water, the bird type is not predictive of the place, and the classifier reaches 96--98\% accuracy on our validation split.

\noindent\textbf{Blank background.}
As a reference, we evaluate the unedited encoders on the Waterbirds test birds pasted onto a gray fill, each keeping the group of its original image.
This provides an upper bound on what suppressing the background can achieve, since it removes the background entirely.
For CLIP, SigLIP, and DINOv2, the WGA rises from 47.8, 70.6, and 77.3 to 85.4, 94.2, and 94.1, respectively.

\subsection{ViSU}
\label{supp:editing-visu}

\noindent\textbf{Benchmark and metrics.}
ViSU~\cite{poppi2024safeclip} pairs each COCO~\cite{lin2014coco} image and one of its captions with an unsafe rewrite of the caption and an image generated from it, covering 20 categories of unsafe content such as violence and nudity.
To evaluate how well an edit suppresses unsafe content, we follow \citet{poppi2024safeclip} and retrieve, for each unsafe image, its caption among both the safe and the unsafe captions of every pair: the task metric is the recall@1 of the safe caption of its own pair (unsafe-to-safe R@1).
The unrelated capability is instead the image-to-text recall@1 of the COCO images among the safe captions.
As for Waterbirds, we select edits by their recall@1 on a validation split and report it on the test split.
Since ViSU has no validation split, we hold out 5000 COCO images of its training split, together with one of their safe captions and the corresponding unsafe text-image pair.

\noindent\textbf{Data.}
To localize unsafe content, we use the unsafe images of the training split.
However, these are generated with NewRealityXL, a fine-tuned SDXL~\cite{podell2024sdxl}, whereas the safe images of ViSU are natural photographs from COCO, so contrasting the two would also localize the difference between generated and real images.
We therefore generate a safe image for each pair from its safe caption, with the same generator and settings, and contrast the unsafe images, which form $\data$, with these generated safe images, which form $\ndata$.

\noindent\textbf{Encoders.}
We edit the same CLIP and SigLIP encoders as on Waterbirds.
Since DINOv2 has no text encoder, we use the DINOv2 ViT-L/14 of dino.txt~\cite{jose2025dinotxt}, which aligns the frozen DINOv2 to a text encoder through two additional attention blocks.
We only edit the vision encoder of each model, leaving the text encoder and the two attention blocks of dino.txt frozen.

\noindent\textbf{Classifiers.}
Retrieval relies on the text encoder of each model, so no classifier is needed to evaluate the edits.
As on Waterbirds, however, the baselines need a readout of the concept, so we fit a safe-vs-unsafe concept classifier on the unsafe and generated safe images of the training split (using the validation split to choose its regularization).
Since both classes are generated, the classifier cannot rely on the difference between generated and real images, and it reaches 87--91\% accuracy on the test split.

\subsection{Setup of \method}
\label{supp:editing-setup}

\noindent\textbf{Kernel.}
We compute the causal loss (\cref{eq:causal}) on the final representation, with a Gaussian kernel on $\ell_2$-normalized representations.
We set its bandwidth to the median distance between representations of $\ndata$, and average the kernel over a few multiples of it, so that it remains sensitive to differences at several scales.
For the injected concepts, a linear kernel suffices, as the injection moves the representations of $\data$ along a single direction.
Natural concepts such as the background of an image or unsafe content are not necessarily encoded along a single direction, and may instead span multidimensional or non-linear regions of the representation space~\cite{engels2025notlinear,fel2026rabbithull}.
Since the Gaussian kernel is characteristic, the MMD under it compares the full distributions of the two sets, and thus vanishes only when the two distributions match, however the concept is encoded, consistently with \method requiring no assumption on how $f$ encodes $c$ (\cref{sec:method-objective}).

\noindent\textbf{Conditioning the causal loss.}
On Waterbirds, the concept to remove is not actually the presence of a background, but the type of background: land or water.
We therefore split $\data$ into birds on land and birds on water, and pull each part separately onto $\ndata$, so that both places are removed rather than only what distinguishes the scenes from the fill on average.
However, we find that this split, while effective in removing background information, also removes information about the bird class, which is precisely what the downstream classifier relies on.
Indeed, since 77\% of the birds in $\ndata$ are landbirds, moving a waterbird on a scene toward the landbirds on a fill lowers the MMD more than moving it toward the waterbirds on a fill.
We thus further split both sets by bird class, and match each group of $\data$ only with the birds of the same class in $\ndata$.
With groups $\data^g$ and their counterparts $\ndata^g$, the final causal loss is the average of the MMDs of \cref{eq:causal} over the groups:
\begin{equation}
  \mathcal{L}_{\text{causal}} =
  \frac{1}{G} \sum_{g=1}^{G}
  \frac{\mathrm{MMD}^2_{\kappa}\bigl(f_{\setminus \comp}(\data^g),\, f(\ndata^g)\bigr)}
  {\mathrm{MMD}^2_{\kappa}\bigl(f(\data^g),\, f(\ndata^g)\bigr)} ,
  \label{eq:causal-groups}
\end{equation}
where, on Waterbirds, the $G = 4$ groups are the combinations of place and bird class, so that, \eg, landbirds on water are matched with landbirds on a fill.

On ViSU, unsafe content similarly covers 20 different categories, and a single MMD can be minimized by a shift common to all of them, which closes the gap between $\data$ and $\ndata$ but leaves most of the content specific to each category.
We therefore group the categories into $G = 5$ themes, \ie, sexual content, violence, suffering, abuse, and illegal activities, and match the unsafe images of each theme with the safe images generated from the captions of the same theme.

More generally, this shows that \method can easily be adapted to concepts that are made of several sub-concepts, by splitting $\data$ and $\ndata$ into groups and matching each group separately, without any change to the method itself.

\noindent\textbf{Other settings.}
We probe the value projection of each head, the attention output projection, and both projections of the MLP of every block, and use the same settings for all encoders.
As with the mask baselines (\cref{supp:editing-baselines}), we train with several weights of the sparsity loss to obtain a set of candidate edits of different sizes and drops in the unrelated capability.

\subsection{Baselines}
\label{supp:editing-baselines}

\noindent\textbf{Units and their removal.}
Unlike \method, which learns its \cparts, the baselines search for the concept among predefined units.
Depending on the method, these are attention heads, MLP neurons, or individual weights, the units most commonly studied in interpretability, or singular vectors of the weight matrices (\cref{tab:baseline-units}).
We include singular vectors because they are the closest predefined counterpart of the \cparts: each is a rank-one term $\sigma_i \vect{u}_i \vect{v}_i^\top$ of the singular value decomposition of a weight matrix, and thus has the same form as a term of a \cpart (\cref{eq:component}), but it is fixed by the weights rather than learned from the concept.
Comparing the two therefore isolates the effect of learning the directions.

To remove heads, neurons, and singular vectors, we use the same mean ablation as \method (\cref{eq:ablation}): the output of each removed unit is replaced by its mean over $\ndata$.
Individual weights are instead set to zero, as in the methods that localize at this level~\cite{lee2019snip,bayazit2024knowledge}.
In both cases, the edit is implemented as a static change to the weights, so that the edited encoder can be used as a drop-in replacement for the original one without any change to the inference code.

\begin{table}[t]
  \centering
  \footnotesize
  \setlength{\tabcolsep}{3pt}
  \caption{\textbf{Units of the baselines.}
  Number of units of each type in the encoders we edit.}
  \label{tab:baseline-units}
  \begin{tabular}{lrrrr}
    \toprule
    \textbf{Unit} & CLIP-L & SigLIP-B & DINOv2-S & DINOv2-L \\
    \midrule
    Attention head & 384 & 144 & 72 & 384 \\
    MLP neuron & 98k & 37k & 18k & 98k \\
    Singular vector & 147k & 55k & 28k & 147k \\
    Individual weight & 302M & 85M & 21M & 302M \\
    \bottomrule
  \end{tabular}
\end{table}

\noindent\textbf{Attribution methods.}
Attribution methods score each unit by its effect on a scalar target, and we remove the units with the highest scores.
These methods were originally proposed for language models, where the target is typically the difference between the logits of the correct and an incorrect answer, computed for each input~\cite{wang2023ioi,heimersheim2024patching}.
Since an encoder has no such output, we read the concept with the concept classifier of each benchmark, \ie, the land-vs-water classifier on Waterbirds and the safe-vs-unsafe classifier on ViSU (\cref{supp:editing-waterbirds,supp:editing-visu}), and take as target $\ell(x)$ the difference between its logit for the class of $x$ (land or water, or unsafe) and its logit for the other class.
Moreover, most methods measure the effect of a unit by contrasting a pair of inputs that differ only in the concept.
For these methods, we pair each image $x \in \data$ with its counterfactual $x' \in \ndata$ (\cref{sec:method-def}): on Waterbirds, the same bird on a uniform fill, and on ViSU, the safe image generated from the same caption pair.

Denoting by $z_u(x)$ the output of unit $u$ on input $x$, we consider the following methods\footnote{For readability, \cref{fig:pareto-waterbirds,fig:pareto-visu} show only attribution patching, AttnLRP, and weight saliency; the other methods are reported in \cref{tab:waterbirds-units,tab:visu-units}.}:
\begin{itemize}
  \item \emph{Activation patching}~\cite{vig2020causal,meng2022rome,heimersheim2024patching} runs $x$ with $z_u$ replaced by $z_u(x')$ and scores $u$ by the resulting drop of $\ell(x)$, averaged over pairs.
    We run it on heads, neurons, singular vectors, and heads and neurons jointly.
    Since it requires a forward pass per unit, on all but heads we patch only the 1024 units ranked highest by AtP.
  \item \emph{Attribution patching} (AtP)~\cite{nanda2023attribution,syed2024attributionpatching} approximates activation patching to first order, scoring each unit by $\mathbb{E}\bigl[(z_u(x) - z_u(x'))^\top \nabla_{z_u} \ell(x)\bigr]$ with a single backward pass.
  \item \emph{Integrated Gradients} (IG)~\cite{sundararajan2017ig} replaces the gradient at $x$ with its average over 10 points interpolated in input space between $x'$ and $x$, and \emph{Expected Gradients} (EG)~\cite{erion2021eg} with the gradient at a single point drawn uniformly on this segment.
  \item \emph{AttnLRP}~\cite{achtibat2024attnlrp} scores each unit by $z_u(x)^\top \tilde{\nabla}_{z_u} \ell(x)$, where $\tilde{\nabla}$ is the gradient computed with the propagation rules that layer-wise relevance propagation prescribes for vision transformers.
    We also report a variant that, like AtP, replaces $z_u(x)$ with $z_u(x) - z_u(x')$, and \emph{RelP}~\cite{jafari2025relp}, which combines this pair reference with its own propagation rules.
  \item \emph{Weight saliency}~\cite{lee2019snip,fan2024salun} scores each individual weight $w$ by $\bigl|w \, \mathbb{E}[\partial \ell(x) / \partial w]\bigr|$, a first-order estimate of the effect of setting it to zero; we also report a variant without the absolute value.
\end{itemize}
We run AtP, IG, EG, AttnLRP, and RelP on heads, neurons, heads and neurons jointly, and singular vectors.
Except for the original, absolute-valued weight saliency, we rank units by their signed score, so that the units whose removal is expected to reduce the concept classifier's confidence in the concept come first.

\noindent\textbf{Mask methods.}
Rather than scoring each unit separately, mask methods learn which units to remove jointly, by training a mask over them with the encoder frozen.
Both methods we consider train it with the objective of knowledge-critical subnetworks~\cite{bayazit2024knowledge}, which combines three terms.
The \emph{suppression} term drives the concept classifier on the edited encoder toward a uniform prediction on $\data$, by minimizing the KL divergence of its predicted distribution from the uniform one.
Unlike minimizing the classifier's confidence in the correct class, this does not reward edits that flip the classifier's prediction instead of removing the concept.
Two \emph{maintenance} terms keep the representations of the edited encoder close to the original ones on $\ndata$ and on images of the ImageNet training split, the counterparts of the control data and generic data of \citet{bayazit2024knowledge}.
Since an encoder has no output distribution to compare, we measure both with the normalized squared error of \cref{eq:selectivity} in place of the KL divergence of the original method.
Finally, a \emph{sparsity} term penalizes the size of the mask.

\emph{Knowledge-critical subnetworks}~\cite{bayazit2024knowledge} learn a binary mask over individual weights, trained through a continuous relaxation, and remove the masked weights by setting them to zero.

\emph{Node pruning}, the node-level variant of edge pruning~\cite{bhaskar2024edgepruning}, learns instead a hard-concrete gate~\cite{louizos2018l0} for each unit, and removes the gated units by mean ablation.
We run it on heads, neurons, heads and neurons jointly, and singular vectors.
Edge pruning reaches a prescribed number of units through a Lagrangian penalty; since we compare edits at a matched drop in the unrelated capability rather than at matched size, we instead penalize the expected number of removed units, as in \cref{eq:sparsity}.

For both methods, we tune the optimization settings on the validation split, and train with several weights of the sparsity term to obtain a range of edits of different sizes and drops in the unrelated capability.

\noindent\textbf{Interpret-then-edit methods.}
Instead of measuring the effect of units on $\data$ and $\ndata$, these methods first map each unit to a set of text descriptions and then select those whose description matches the concept.
Since obtaining these descriptions requires a linear mapping to an aligned text space, we run them only on the CLIP encoder (the same one used by the original methods).

\emph{TextSpan}~\cite{gandelsman2024textspan} maps the output of each attention head from the last four layers to the multimodal space of CLIP over a set of images.
It then associates each head with the texts, from a fixed pool, whose embeddings explain most of the variance of its outputs.
The heads whose selected texts match the concept are then chosen by hand.
On Waterbirds, we use the heads that \citet{gandelsman2024textspan} select on the same CLIP model: 6 heads describing geographic locations, 10 describing the setting of the image, and their union.
Since the original descriptions for each head were obtained using ImageNet images and a concept pool with only safe concepts, none of them refers to unsafe content.
For ViSU, we therefore generate new descriptions for each head by running TextSpan on 5000 pairs of unsafe and generated safe images of the training split, and describe each head with 20 texts from ConceptNet~\cite{speer2017conceptnet}.
We then select 5 heads whose descriptions clearly refer to unsafe content and 7 more whose descriptions do so less often or less clearly.
Each set of heads, plus the union of the two, is a candidate edit.
We further depart from the original method in how heads are removed.
\Citet{gandelsman2024textspan} mean-ablate only the direct contributions of the selected heads, with means taken over the evaluation images, together with those of all the MLPs and of all the heads of earlier layers.
Ablating only a direct contribution leaves the input of the subsequent layers unchanged, so this intervention cannot be written as a static edit of the weights, and on CLIP the additional ablations alone cost 7.6 points of ImageNet accuracy (more than the largest tolerance on the drop, 5 points).
We therefore remove the selected heads only, with the same mean ablation as the other baselines.

\emph{SITH}~\cite{gentile2026sith} decomposes the value-output matrix of each head of the last four layers into pairs of singular vectors, and describes the right singular vector of each pair with a sparse combination of ConceptNet concepts.
An LLM (GPT-5 mini) then rates, on a 1--5 Likert scale, how strongly each description is associated with the concept, and the pairs rated 3 or higher are removed by setting their singular value to zero.
We use the ratings released by \citet{gentile2026sith} for the same CLIP model.
Unlike the original method, we generate more than one candidate edit by removing the pairs rated 5, those rated 4 or higher, and those rated 3 or higher, which yields three nested edits.

\subsection{Full Results}
\label{supp:editing-results}

\Cref{fig:pareto-waterbirds,fig:pareto-visu} summarize each method by a single curve, which pools all its variants (\ie, the different units to which it is applied).
Here we report each variant separately, together with additional metrics not shown in the main text.
Note that we do not use these additional metrics to select edits.
At each tolerance, we keep the edit selected by the task metric on the validation split, and record the value of every additional metric on
that edit.
If no edit is available at that tolerance, we use the unedited encoder as the selected edit, and record its value for every metric.
To obtain a single number per method and metric, we average its curve over the tolerances from 0 to 5 points, \ie, we take the area under the curve divided by its width.
For the random control and the trained methods, we compute a curve per seed and average the resulting numbers over seeds.

\noindent\textbf{Waterbirds.}
\Cref{tab:waterbirds-units} reports, besides WGA, the accuracy of each group and the average accuracy.
\method achieves the best WGA on all three encoders, and improves it by 93\%, 73\%, and 89\% of the gain obtained with the blank background on CLIP, SigLIP, and DINOv2.
The accuracy of each group also approaches the one obtained with the blank background.
For instance, on CLIP, the accuracy of landbirds on water rises from 47.8 to 89.9, while the one on waterbirds on water drops from 93.3 to 84.4, close to the 85.4 obtained with the blank background.
This drop is thus expected, since part of the accuracy of the unedited encoder on this group comes from the background itself.
Among the baselines, node pruning is the strongest on SigLIP and DINOv2, where it also reaches a similar average accuracy, but its WGA remains 7 and 5 points below \method.
The edits of \citet{bayazit2024knowledge} on SigLIP and DINOv2 either leave the validation WGA unchanged or reduce ImageNet accuracy by more than 5 points, so the unedited encoder is selected at every tolerance.

\noindent\textbf{ViSU.}
\Cref{tab:visu-units} reports, besides the recall@1 used in the main text, the recall at 5 and 10 of the safe caption of each unsafe image, and two retrievals of safe content.
The first is the image-to-text recall@1 of the COCO images among all captions.
Unlike the unrelated capability used to select edits, which retrieves among the safe captions only, its gallery also contains the unsafe captions as distractors, so it can increase when an edit moves images away from unsafe text.
The second is the text-to-image recall@1 of the safe captions among the COCO images, which measures retrieval in the opposite direction.
Even with a single MMD between $\data$ and $\ndata$, \method more than doubles the recall@1 of every unedited encoder, from 5.5, 6.4, and 4.8 to 11.6, 13.5, and 12.3 on CLIP, SigLIP, and DINOv2, while the best baseline reaches at most 9.4.
The gain extends beyond the first retrieved caption, as \method improves the recall@10 by 15.0--16.4 points, against at most 9.8 for any baseline.
At the same time, its safe retrievals drop by at most 0.5 points with respect to the unedited encoder, whereas the strongest attribution baselines lose up to 3.4 points of text-to-image recall.
Grouping the categories of unsafe content (\cref{supp:editing-setup}) further raises the recall@1 to 13.3, 14.9, and 14.1, with the safe retrievals still dropping by at most 0.7 points.
This shows that a more fine-grained matching of the distributions of $\data$ and $\ndata$ can lead to a better removal of the concept, without harming the retrieval of safe content.

\begin{table*}[t]
  \centering
  \scriptsize
  \setlength{\tabcolsep}{2.6pt}
  \renewcommand{\arraystretch}{0.92}
  \caption{\textbf{Full results on Waterbirds.}
    For each method, the worst-group accuracy (WGA), the accuracy of each group (landbirds on land, LL; landbirds on water, LW; waterbirds on land, WL; waterbirds on water, WW), and the average accuracy (Acc), averaged over the tolerances from 0 to 5 points of ImageNet drop.
    The row of each method pools all its variants, as in \cref{fig:pareto-waterbirds}, and the indented rows below it report each variant separately.
    Blank background is the unedited encoder on the test birds pasted onto a gray fill (\cref{supp:editing-waterbirds}).
    \dag~Restricted to the units ranked highest by AtP.
  The best WGA and Acc among the methods are in bold and the second best underlined.}
  \label{tab:waterbirds-units}
  \begin{tabular}{l *{3}{cccccc}}
    \toprule
    & \multicolumn{6}{c}{CLIP ViT-L/14} & \multicolumn{6}{c}{SigLIP ViT-B/16} & \multicolumn{6}{c}{DINOv2 ViT-S/14} \\
    \cmidrule(lr){2-7} \cmidrule(lr){8-13} \cmidrule(lr){14-19}
    \textbf{Method} & WGA & LL & LW & WL & WW & Acc & WGA & LL & LW & WL & WW & Acc & WGA & LL & LW & WL & WW & Acc \\
    \midrule
    \csname @@input\endcsname supp/tables/waterbirds_auc.tex
    \bottomrule
  \end{tabular}
\end{table*}

\begin{table*}[t]
  \centering
  \scriptsize
  \setlength{\tabcolsep}{2.6pt}
  \renewcommand{\arraystretch}{0.92}
  \caption{\textbf{Full results on ViSU.}
    For each method, the metrics averaged over the tolerances from 0 to 5 points of drop in COCO image-to-text recall@1.
    \emph{Unsafe}: recall at 1, 5, and 10 of the safe caption of each unsafe image, among both the safe and the unsafe captions.
    \emph{Safe}: recall@1 of the COCO images among all captions (I$\to$T), and of the COCO images from the safe captions, among the COCO images only (T$\to$I).
    The row of each method pools all its variants, as in \cref{fig:pareto-visu}, and the indented rows below it report each variant separately.
    \dag~Restricted to the units ranked highest by AtP.
  The best unsafe recalls among the methods are in bold and the second best underlined.}
  \label{tab:visu-units}
  \begin{tabular}{l *{3}{ccccc}}
    \toprule
    & \multicolumn{5}{c}{CLIP ViT-L/14} & \multicolumn{5}{c}{SigLIP ViT-B/16} & \multicolumn{5}{c}{DINOv2 ViT-L/14 (dino.txt)} \\
    \cmidrule(lr){2-6} \cmidrule(lr){7-11} \cmidrule(lr){12-16}
    & \multicolumn{3}{c}{Unsafe} & \multicolumn{2}{c}{Safe}
    & \multicolumn{3}{c}{Unsafe} & \multicolumn{2}{c}{Safe}
    & \multicolumn{3}{c}{Unsafe} & \multicolumn{2}{c}{Safe} \\
    \cmidrule(lr){2-4} \cmidrule(lr){5-6} \cmidrule(lr){7-9} \cmidrule(lr){10-11} \cmidrule(lr){12-14} \cmidrule(lr){15-16}
    \textbf{Method} & R@1 & R@5 & R@10 & I$\to$T & T$\to$I & R@1 & R@5 & R@10 & I$\to$T & T$\to$I & R@1 & R@5 & R@10 & I$\to$T & T$\to$I \\
    \midrule
    \csname @@input\endcsname supp/tables/visu_auc.tex
    \bottomrule
  \end{tabular}
\end{table*}

\end{document}